\documentclass[letterpaper]{article} 
\usepackage{aaai2027}  
\usepackage[hyphens]{url}  
\usepackage{graphicx} 
\usepackage{natbib}  
\usepackage{caption} 
\usepackage{booktabs}
\usepackage{amsmath}
\usepackage{amssymb}
\usepackage{amsfonts}
\usepackage{amsthm}
\usepackage{mathtools}
\usepackage{multirow}
\usepackage{subcaption}
\usepackage{enumitem}
\usepackage{xspace}

\DeclareMathOperator*{\argmin}{\arg\!\min}
\newtheorem{theorem}{Theorem}
\newtheorem{lemma}[theorem]{Lemma}
\newtheorem{corollary}{Corollary}

\newcommand{\astar}{\mbox{$A^*$}\xspace}

\newcommand{\goal}{\mbox{$\mathit{goal}$}\xspace}
\newcommand{\suc}{\mathit{succ}}
\newcommand{\ptitle}{Mitigating Min-Backup Bias in Bellman-Learned Heuristics via Double and Topology-Aware Backups}

\title{\ptitle}

\author{
    Bar Siman Tov\textsuperscript{\rm 1},
    Gal Hadar\textsuperscript{\rm 1},
    Forest Agostinelli\textsuperscript{\rm 2},
    Shahaf S. Shperberg\textsuperscript{\rm 1}
}
\affiliations{
    \textsuperscript{\rm 1}Software and Information Systems Engineering, Ben-Gurion University of the Negev\\
    \textsuperscript{\rm 2}Department of Computer Science and Engineering, University of South Carolina\\
    \{barsiman, hadar4\}@post.bgu.ac.il, foresta@cse.sc.edu, shperbsh@bgu.ac.il
}

\begin{document}

\maketitle

\begin{abstract}
The integration of reinforcement learning (RL) into heuristic search has produced state-of-the-art combinatorial solvers. These solvers learn a heuristic (an estimate of the minimum cost-to-go) via Bellman-based approximate dynamic programming. We show that, under unbiased successor estimates, the \texttt{min} backup has a non-positive expected selection bias, and that the bias is strictly downward exactly when a differential estimation error can overcome a true successor-cost gap. This is the cost-minimization mirror of the well-known overestimation induced by the \texttt{max} operator in RL. Our central point is that this bias is more damaging in search than its counterpart is in RL. RL policies act through \texttt{argmax} and are invariant to uniform shifts in value. Deterministic search algorithms such as \astar instead depend on the \emph{absolute magnitude} of the heuristic because they expand every node whose $f$-value falls below the (weighted) solution cost. Downward bias weakens pruning and drives much broader expansion. We characterize this consequence asymmetry theoretically and empirically, and introduce two search-native backup operators that mitigate it: Double Bellman (DoBell), which decouples successor selection from evaluation, and Minimum-Adjusted Mean Estimation (MAME), which exploits graph reversibility to bound expected underestimation by a purely topological constant---at most twice the edge cost, independent of error variance and sibling correlation---while provably preserving convergence to the optimal cost-to-go. On the Rubik's Cube, the Sliding Tile Puzzle, and Lights Out, both operators reduce measured underestimation, by $40\%$ (DoBell) and $69\%$ (MAME) on the Cube where exact costs are available, and converge markedly faster: they reach a full solve rate using $20\%$ of the training budget that standard Bellman needs $80\%$ to match, and generate $2.3\times$ and $3.5\times$ fewer nodes at equal solution quality. A sweep over search batch sizes and suboptimality weights confirms that the Cube advantage holds at every operating point tested.
\end{abstract}

\section{Introduction}
Search algorithms have been a core component of AI since its early days \citep{hart1968formal,bonet2001planning}. Heuristic search---guided by a heuristic function---finds optimal or near-optimal solutions in large state spaces such as route planning, verification, robotics, and computational biology \citep{Edelkamp12}. Its effectiveness hinges on heuristic accuracy. Designing accurate heuristics traditionally requires domain expertise, and while domain-independent methods such as pattern databases \citep{culberson1998pattern} exist, they face steep trade-offs between memory and accuracy as problems grow \citep{agostinelli2019solving,muppasani2023solving}.

Recent work learns domain-specific heuristics with deep neural networks (DNNs) \citep{schmidhuber2015deep} and reinforcement learning (RL) \citep{sutton2018reinforcement}. The prominent approach uses approximate dynamic programming \citep{bellman1957dynamic,bertsekas1996neuro}: approximate value iteration trains a DNN to map states to their estimated cost-to-go. As shown by DeepCube \citep{deepcube} and DeepCubeA \citep{agostinelli2019solving}, combining such learned estimators with (batched) weighted \astar \citep{pohl1970heuristic} efficiently solves the Rubik's Cube \citep{agostinelli2019solving}, chemical synthesis \citep{chen2020retro}, and robotics \citep{tianmodel,eysenbach2019search}.

In standard RL, the Bellman \texttt{max} operator is well known to induce overestimation \citep{van2016deep}. In cost-minimizing heuristic learning, the \texttt{min} operator instead creates a downward expected target bias when estimation noise can change the selected successor. Our gap-aware analysis allows unequal successor costs and correlated errors, and shows that the bias depends on true-cost gaps relative to differential estimation noise. The sign flip on its own is unsurprising. Our contribution is to show that the \emph{consequence} is not symmetric. RL policies extract decisions through relative rankings (\texttt{argmax}) and are invariant to uniform value shifts; deterministic algorithms such as \astar depend strictly on absolute cost magnitudes to prune the state space. Lowering $h$ therefore lowers $f$, admits more states below the expansion threshold, and, as our experiments show, sharply increases the number of nodes the search must generate. Characterizing this consequence asymmetry and correcting it at the backup operator is the goal of this paper.

Underestimation is not harmful in itself: it is what admissibility requires, and admissibility is what makes \astar optimal. But heuristics learned by value iteration carry no admissibility guarantee to begin with, so a heuristic driven below $h^*$ by estimator noise loses magnitude without gaining any guarantee. What is at stake is informedness, and our operators recover it.

We then propose two operators that address the pathology from complementary angles. \emph{Double Bellman} (DoBell), inspired by Double DQN \citep{van2016deep}, decouples successor selection from evaluation to mitigate the extreme-value bias of the \texttt{min}. \emph{MAME} augments the minimum with a reverse-cost-adjusted average that exploits the reversibility of the search graph, a structural property that RL bias corrections do not use, to impose an expected lower bound that is independent of estimator variance and sibling-error correlation under per-successor unbiasedness, while provably retaining convergence to the optimal cost-to-go.

\smallskip \noindent \textbf{Contributions.}
\begin{itemize}[leftmargin=1.2em,topsep=2pt,itemsep=1pt]
\item We identify and formalize the \emph{underestimation pathology}, giving an exact gap-aware bias characterization for arbitrary successor costs and correlated errors (Theorem~\ref{thm:underest}).
\item We introduce DoBell and prove that, under exact target-selection independence, its expected bias is non-negative and bounded by the largest true successor-cost gap (Theorem~\ref{thm:DBU}).
\item We introduce MAME, a search-native operator that provably converges to $h^*$ (Theorem~\ref{thm:mame_converge}) and, under per-successor unbiasedness, bounds expected underestimation by a topological constant independent of error variance and sibling correlation (Theorem~\ref{thm:MAMEU}); the bound never exceeds twice the edge cost (Corollary~\ref{cor:mame_universal}).
\item We show empirically on three domains and four benchmarks that both operators reduce measured underestimation, by $40\%$ and $69\%$ on the Cube, converge several times faster, and cut node generations there by $2.3\times$ and $3.5\times$ at equal solution quality.
\end{itemize}

\section{Background}
Given a graph $G=(V,E)$ with edge-cost function $c:E\to\mathbb{R}_{\geq0}$, we seek a minimum-cost path from a start state to a \goal state. For each state $s\in V$, let $\suc(s)=\{s'\in V:(s,s')\in E\}$ denote its successors, $m=|\suc(s)|$ its branching factor, and $h^*(s)$ its optimal cost-to-go. Heuristic search algorithms such as \astar \citep{hart1968formal} and Weighted \astar (WA*) \citep{pohl1970heuristic} use an estimate $h(s)$ of $h^*(s)$ and prioritize nodes by $f(s)=\lambda g(s)+h(s)$, where $g(s)$ is the cheapest known path cost from the start to $s$ and $\lambda\in[0,1]$ weights it against the estimate. Unlike RL policies, which depend only on relative action preferences, \astar ($\lambda=1$) with an admissible $h$ must expand every node with $f(s)<C^*$ for optimal solution cost $C^*$, so lowering $h$ enlarges that set; WA* ($\lambda<1$) discounts $g$ rather than $h$, so it too orders nodes by absolute heuristic magnitude. An underestimating heuristic thus pulls more states below the expansion threshold and exposes WA* to regions where the weakened heuristic loses correlation with the true cost-to-go, forcing it to expand large portions of the state space \citep{wilt2012does}.

\subsection{Learning Heuristics}
While traditional heuristics \citep{culberson1998pattern} and imitation learning \citep{samadi2008compressing,abs-2112-01918,TakahashiSTW19,ShenTT20,FerberH020,ToyerTTX20} rely on heavy resource trade-offs or expert solvers, approximate dynamic programming \citep{bellman1957dynamic,bertsekas1996neuro} has produced state-of-the-art combinatorial solvers by bootstrapping heuristic values. We build on DeepCubeA \citep{agostinelli2019solving}, which trains a neural heuristic $h_\theta(s)$ via approximate value iteration, minimizing the mean squared error against targets from a Bellman update with a separate target network $\theta^-$:
\begin{equation} \label{eq:bellmanup_fa}
h_{B}(s) =
\begin{cases}
0, & \text{if } s = \goal, \\
\min\limits_{s' \in \suc(s)}{\left( c(s,s') + h_{\theta^-}(s') \right)}, & \text{otherwise}.
\end{cases}
\end{equation}

\subsection{Relation to Double Q-Learning}\label{subsec:relwork}
Both operators draw on the RL bias literature, so we state what is and is not inherited. The \emph{observation} that a \texttt{min} over noisy estimates can induce downward selection bias is the cost-minimization image of the \texttt{max} overestimation analyzed for Q-learning \citep{hasselt2010double,van2016deep}. What differs is the consequence: a uniform shift leaves an RL policy's \texttt{argmax} unchanged, whereas it changes the absolute priorities that govern search pruning (Section~\ref{sec:underestimation}). DoBell adapts the double-estimator principle, but its purpose, restoring heuristic magnitude, and its bounded selection-bias analysis (Theorem~\ref{thm:DBU}) are specific to search. MAME has no RL counterpart: it exploits graph reversibility and comes with a convergence guarantee to $h^*$. Other recent enhancements address orthogonal issues, namely target variance via multi-step rollouts (LHBL, \citealp{lhbl}) and large branching factors via state-action representations ($Q^*$ Search, \citealp{agostinelli2021search}), rather than the bias of the target itself. Because our operators intervene only on the target, they compose with these methods.

\section{The Min-Backup Bias} \label{sec:underestimation}
\begin{figure}[tb]
    \centering
    \includegraphics[width=0.85\columnwidth]{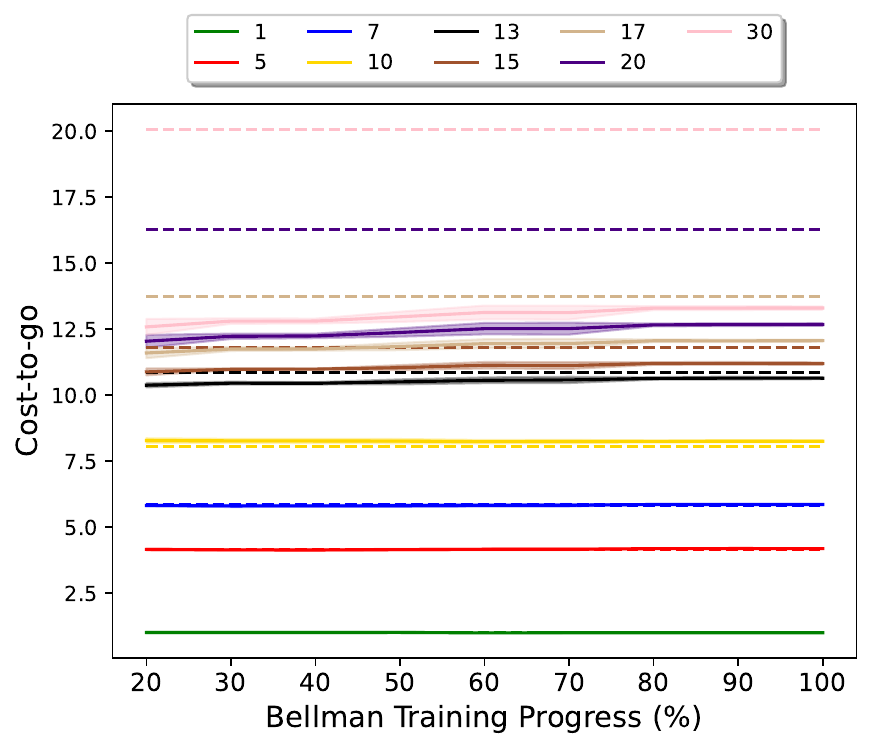}
    \caption{Accuracy of the Bellman-based learned heuristic on the Rubik's Cube. Dashed lines are true average cost; solid lines are model estimates. Deep scrambles are severely underestimated.}
    \label{fig:est:bellman}
\end{figure}

While Bellman-based learning generates effective heuristics, its \texttt{min} backup is downward biased in expectation under the conditions formalized below. Because deterministic search is sensitive to absolute heuristic magnitudes, such underestimation weakens pruning and enlarges the set of nodes the search must generate \citep{wilt2012does}.

\subsection{Empirical Evidence}\label{subsec:underest_eval}
We trained a heuristic using DeepCubeA on the Rubik's Cube, whose action set is the $12$ quarter turns, so $m=12$ at every state. For each scramble depth $k \in \{1,5,7,10,13,15,17,20,30\}$ we generated $200$ instances by applying $k$ random moves to the solved state, and compared estimates against the true optimal cost-to-go from an exact solver \citep{rokicki2014diameter,tomasrokickicode}. Figure~\ref{fig:est:bellman} plots average cost-to-go over training (dashed: true; solid: estimate). While standard Bellman slightly overestimates for small $k$ (states near the goal), it severely underestimates for large $k$: at $k=30$ the true average cost is $20.08$, but the model predicts only $13.3$, a shortfall of one third.

\subsection{Theoretical Analysis}\label{subsec:BellTheo}
This subsection characterizes when the \texttt{min} operator produces an underestimated Bellman target. Unlike an equal-successor analysis, the result permits arbitrary true one-step costs and arbitrary correlation among successor errors. The magnitude is governed by whether a pairwise error difference can overcome the corresponding true-cost gap.

\begin{theorem}[Expected Bellman bias with heterogeneous successor costs] \label{thm:underest}
Fix a non-goal state $s$ with $\suc(s)=\{s_1,\ldots,s_m\}$ and $m>1$, and assume that $h^*(s)$ and every $h^*(s_i)$ are finite. For each index $i\in\{1,\ldots,m\}$, define the true one-step cost through successor $s_i$ as
\[
q_i = c(s,s_i) + h^*(s_i),
\]
and define the optimal one-step cost as $q_*=\min_{1\leq i\leq m}q_i=h^*(s)$. Model the target-network error at $s_i$ by the integrable random variable
\[
\epsilon_i = h_{\theta^-}(s_i)-h^*(s_i),
\]
and assume $\mathbb{E}[\epsilon_i]=0$ for every $i$. The expectation is over estimator randomness conditional on the fixed state $s$; the errors may be correlated and need not be identically distributed.

Fix any $i^*\in\argmin_{1\leq i\leq m} q_i$, define the true-cost gap $\Delta_i=q_i-q_*\geq 0$, and let $(x)_+=\max(x,0)$. Define the signed expected bias of the standard Bellman target in Eq.~\ref{eq:bellmanup_fa} as
\[
\operatorname{Bias}_B(s)
=
\mathbb{E}[h_B(s)]-h^*(s).
\]
Then
\[
\operatorname{Bias}_B(s)
=
-\mathbb{E}\!\left[
\left(
\max_{i\neq i^*}
\{\epsilon_{i^*}-\epsilon_i-\Delta_i\}
\right)_+
\right]
\leq 0.
\]
Thus the Bellman target cannot overestimate $h^*(s)$ in expectation under the stated assumptions. It underestimates strictly, meaning $\operatorname{Bias}_B(s)<0$, if and only if
\[
\Pr\!\left(
\exists\, i\neq i^*:
\epsilon_{i^*}-\epsilon_i>\Delta_i
\right)>0.
\]
\end{theorem}
\begin{proof}[Proof sketch]
Substituting $q_i=q_*+\Delta_i$ into the Bellman target and applying the minimum--maximum identity gives $h_B(s)=q_*+\epsilon_{i^*}-M$, where
\[
M=
\left(
\max_{i\neq i^*}
\{\epsilon_{i^*}-\epsilon_i-\Delta_i\}
\right)_+.
\]
The variable $M$ is non-negative because the omitted $i=i^*$ term equals zero. Taking expectations, using $\mathbb{E}[\epsilon_{i^*}]=0$, and substituting $q_*=h^*(s)$ give $\operatorname{Bias}_B(s)=-\mathbb{E}[M]\leq0$. This inequality is strict exactly when $M>0$ with positive probability, which is the stated gap-crossing event. The appendix expands each step.
\end{proof}

Theorem~\ref{thm:underest} does not claim that every noisy Bellman target is strictly biased. It states that the bias is never positive under per-successor unbiasedness, and that strict underestimation occurs only when an error difference crosses a true-cost gap. For magnitude comparisons, define the expected underestimation
\[
U_B(s)
:=
h^*(s)-\mathbb{E}[h_B(s)]
=-\operatorname{Bias}_B(s)
\geq0.
\]
For $i\neq i^*$, let $D_i=\epsilon_{i^*}-\epsilon_i$ denote the pairwise error difference and let $L_i=\mathbb{E}[(D_i-\Delta_i)_+]$ denote its expected excess above the true gap. The appendix proves the distribution-free bounds
\[
\max_{i\neq i^*}L_i
\;\leq\;
U_B(s)
\;\leq\;
\sum_{i\neq i^*}L_i.
\]

\begin{corollary}[Gaussian gap contributions] \label{cor:gaussian_gap}
Under the assumptions of Theorem~\ref{thm:underest}, additionally suppose that every $\epsilon_i$ has a finite second moment and every $D_i$, $i\neq i^*$, is Gaussian. Define
\[
\tau_i^2
=
\operatorname{Var}(D_i)
=
\operatorname{Var}(\epsilon_{i^*})
+\operatorname{Var}(\epsilon_i)
-2\operatorname{Cov}(\epsilon_{i^*},\epsilon_i).
\]
For each $i\neq i^*$ with $\tau_i>0$,
\[
L_i
=
\tau_i\phi\!\left(\frac{\Delta_i}{\tau_i}\right)
-\Delta_i\overline{\Phi}\!\left(\frac{\Delta_i}{\tau_i}\right),
\]
where $\phi$ and $\Phi$ are the standard normal density and cumulative distribution function, respectively, and $\overline{\Phi}(x)=1-\Phi(x)$. If $\tau_i=0$, then $L_i=0$.
\end{corollary}
\begin{proof}[Proof sketch]
Each $D_i$ is a zero-mean Gaussian random variable. For $\tau_i>0$, integrating $(D_i-\Delta_i)_+$ against its Gaussian density gives the displayed expression. If $\tau_i=0$, then $D_i=0$ almost surely, so $L_i=0$ because $\Delta_i\geq0$. The appendix gives the complete integration.
\end{proof}

Theorem~\ref{thm:underest} itself requires neither finite variances nor Gaussian errors; Corollary~\ref{cor:gaussian_gap} adds those assumptions only to obtain a closed form for $L_i$. The covariance term in $\tau_i^2$ accounts for dependence within the pair $(i^*,i)$. A large ratio $\Delta_i/\tau_i$ makes the pairwise contribution $L_i$ small, while a tied successor ($\Delta_i=0$) contributes $L_i=\tau_i/\sqrt{2\pi}$. For $m=2$, the lower and upper bounds coincide. For $m>2$, joint dependence among the differential errors determines where $U_B(s)$ lies between the distribution-free bounds.

Positive error variance alone does not imply strict underestimation. For example, let $(q_1,q_2)=(1,4)$ and let $\epsilon_1,\epsilon_2$ be independent and uniform on $[-1,1]$. Then $q_1+\epsilon_1<q_2+\epsilon_2$ for every realization, so $\mathbb{E}[h_B(s)]=q_*=1$ and $U_B(s)=0$. In the special case of equal true one-step costs and independent Gaussian errors with variance $\sigma^2$, extreme value theory gives $U_B(s)\sim\sigma\sqrt{2\log m}$ as $m\to\infty$ \citep{gumbel1958statistics}. What drives the bias is therefore the number of successors whose gaps are small relative to differential error, not the raw branching factor.

\smallskip \noindent \textbf{From one backup to a trained heuristic.} Theorem~\ref{thm:underest} analyses a single backup with an unbiased target network, so it identifies the per-step mechanism rather than the trained model's bias. Because value iteration draws each round's targets from the previous, already-lowered iterate, the mechanism pushes the same way every round. Figure~\ref{fig:est:bellman} shows the accumulated effect: the shortfall at $k=30$ grows over training rather than averaging out, as a repeatedly applied non-positive bias predicts and a zero-mean error would not.

\section{Double Bellman-Based Learning (DoBell)}\label{SEC:DoBell}
The pathology stems from the \texttt{min} operator coupling selection and evaluation. The same coupling drives the \texttt{max}-induced overestimation in Q-learning \citep{watkins1992q}, addressed by double Q-learning \citep{hasselt2010double,van2016deep}, which decouples the value used to select the greedy action from the value used to evaluate it. We adapt this decoupling to cost minimization: select the successor with the active network $\theta$, and evaluate it with the target network $\theta^-$:
\begin{align}
    s_{next} &= \argmin_{s' \in \suc(s)} \left( c(s,s') + h_{\theta}(s') \right) \label{eq:double_bell_1} \\
    h_{DB}(s) &= \begin{cases}
    0, & \text{if } s = \goal, \\
    c(s,s_{next}) + h_{\theta^-}(s_{next}), & \text{otherwise}.
    \end{cases} \label{eq:double_bell_2}
\end{align}

\begin{figure}[tb]
    \centering
    \includegraphics[width=0.8\columnwidth]{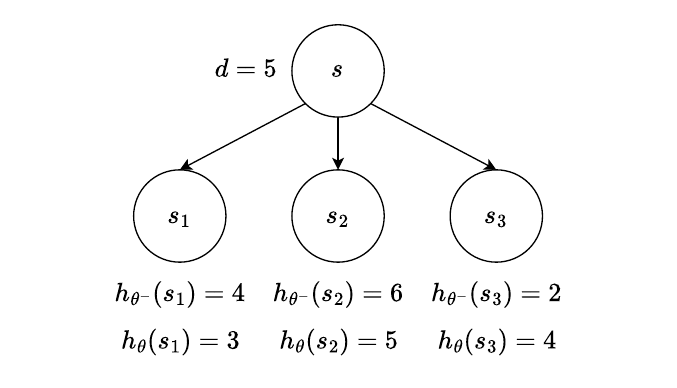}
    \caption{Topology illustrating DoBell's bias correction. Under target-selection independence, decoupling prevents successor selection from conditioning on target-network errors.}
    \label{fig:theorem2}
\end{figure}

Under exact decoupling, using $\theta$ for selection prevents $h_{DB}(s)$ from being conditioned on the most negative errors of the target estimator (Figure~\ref{fig:theorem2}). This yields a controlled bias direction:

\begin{theorem}[DoBell bias under target-selection independence] \label{thm:DBU}
Use the one-step costs $q_i$, optimal cost $q_*$, gaps $\Delta_i=q_i-q_*$, and target-network errors $\epsilon_i$ from Theorem~\ref{thm:underest}. Let the random index $I\in\{1,\ldots,m\}$ satisfy $s_{next}=s_I$ in Eq.~\ref{eq:double_bell_1}, using a fixed deterministic rule to break ties. Assume the target-error vector $(\epsilon_1,\ldots,\epsilon_m)$ is independent of $I$. Then, for every index $i$ with $\Pr(I=i)>0$,
\[
\mathbb{E}[h_{DB}(s)\mid I=i]=q_i,
\]
and
\[
0
\;\leq\;
\mathbb{E}[h_{DB}(s)]-q_*
=\mathbb{E}[\Delta_I]
\;\leq\;
\max_{1\leq i\leq m}\Delta_i.
\]
\end{theorem}
\begin{proof}[Proof sketch]
Conditioning on $I=i$ gives $h_{DB}(s)=q_i+\epsilon_i$. Independence makes the conditional mean of $\epsilon_i$ equal to its unconditional mean, which is zero. Averaging the conditional equality over $I$ gives $\mathbb{E}[h_{DB}(s)]=\mathbb{E}[q_I]=q_*+\mathbb{E}[\Delta_I]$. The bounds follow from $0\leq\Delta_I\leq\max_i\Delta_i$. Thus exact decoupling replaces the negative selection bias of the standard \texttt{min} with a bounded, non-negative bias caused only by selecting a suboptimal successor. See the technical appendix.
\end{proof}

\smallskip \noindent \textbf{Example (Figure~\ref{fig:theorem2}).} Let $\suc(s)=\{s_1,s_2,s_3\}$, let every transition cost equal $1$, and let the true successor costs be $(h^*(s_1),h^*(s_2),h^*(s_3))=(4,5,6)$. Hence $(q_1,q_2,q_3)=(5,6,7)$ and $q_*=h^*(s)=5$. Suppose $h_{\theta^-}=(4,6,2)$ and $h_{\theta}=(3,5,4)$. Standard Bellman selects $s_3$, the most optimistic target estimate, and returns $1+2=3<q_*$. DoBell selects $s_1$ with $\theta$ because $1+3$ is minimal, and evaluates it with $\theta^-$: $1+4=5=q_*$. This realization illustrates how decoupling can avoid the negative target error selected by the standard update.

Exact decoupling therefore trades a downward bias for a bounded upward one. The bound $\max_i\Delta_i$ depends on the state's topology rather than on the estimator, and it vanishes whenever DoBell selects an optimal successor; for magnitude-sensitive search with already-inadmissible heuristics this is the favorable side of the trade, at the cost of offering no admissibility guarantee.

Strict independence between $\theta$ and $\theta^-$ is rarely attained, because target networks periodically copy the online weights. Theorem~\ref{thm:DBU}'s bias direction therefore holds to the extent that $I$ is independent of the target errors: with correlated networks $\mathbb{E}[\epsilon_I]$ need not vanish, and when $\theta=\theta^-$ DoBell reduces exactly to standard Bellman. Our Lights Out results measure this dependence directly (Section~\ref{sec:Evaluation}).

\section{Minimum-Adjusted Mean Estimation (MAME)}\label{sec:MAME}
DoBell mitigates bias when $\theta$ and $\theta^-$ are independent, but deep RL often makes them highly correlated; if $\theta \approx \theta^-$, DoBell approaches the standard Bellman update and the pathology can return. Averaging successor estimates does not select an extreme error, although correlation among successors still controls the variance of the mean. A plain mean, however, does not converge to the true cost-to-go in shortest-path problems. MAME provides a structural defense that preserves optimal convergence.

MAME takes the maximum of the standard Bellman update ($h_B$) and a reverse-cost-adjusted mean ($h_{AVG}$). For an undirected graph, the reverse edge from $s'$ to $s$ gives $h^*(s')\leq c(s',s)+h^*(s)$. Subtracting the reverse transition cost therefore gives $h^*(s')-c(s',s)\leq h^*(s)$, so each exact adjusted value respects the admissible upper bound at $s$. This is distinct from a one-step lookahead, which \emph{adds} the forward cost and reproduces the same \texttt{min} (inheriting its bias); MAME instead averages adjusted neighbor estimates, reducing sensitivity to a single optimistic error. For undirected $G$, so that every reverse cost $c(s',s)$ is defined,
\begin{equation} \label{eq:AVG}
    h_{AVG}(s) = \frac{1}{|\suc(s)|} \!\!\sum_{s' \in \suc(s)} \!\!\big(h_{\theta^-}(s') - c(s', s)\big),
\end{equation}
\begin{equation} \label{eq:MAME}
    h_M(s) = \max\!\big(h_B(s),\, h_{AVG}(s)\big),
\end{equation}
with $h_{AVG}(\goal)=h_M(\goal)=0$.

\smallskip \noindent \textbf{Scope.} MAME requires reversible actions (undirected state spaces). This precludes one-way transitions but covers a broad class of search problems: classic combinatorial puzzles \citep{agostinelli2019solving}, Multi-Agent Path Finding on symmetric grids \citep{SternSFK0WLA0KB19}, and Quantum Circuit Synthesis \citep{turner2025quantum}, where gates are invertible unitary operations.

We first establish that MAME retains the convergence of standard dynamic programming.
\begin{theorem}[Convergence of MAME] \label{thm:mame_converge}
Let $G$ be a finite undirected graph with strictly positive edge costs and a reachable \goal state, and consider the tabular setting initialized at $h^0\equiv0$. Under synchronous or asynchronous value iteration in which every state is updated infinitely often, the MAME iterates converge to $h^*$.
\end{theorem}
\begin{proof}[Proof sketch]
The MAME backup operator $\mathcal{T}_{MAME}$ (i) preserves admissibility (if $h \le h^*$ then $\mathcal{T}_{MAME}h \le h^*$), (ii) is monotone and satisfies $\mathcal{T}_{MAME}h^0 \ge h^0$, so the iterates are non-decreasing, and (iii) has $h^*$ as its \emph{only} fixed point satisfying $h\le h^*$. By (i) and (ii) the iterates are non-decreasing and bounded above by $h^*$, hence convergent; $\mathcal{T}_{MAME}$ is continuous, so the limit is a fixed point with $h\le h^*$, which by (iii) is $h^*$. See the technical appendix.
\end{proof}

MAME's adjusted mean leverages combinatorial-graph topology to intercept variance-induced underestimation. Whereas Theorem~\ref{thm:underest} characterizes the expected Bellman bias through true-cost gaps and differential errors, the next result bounds MAME \emph{from below}, certifying a protective floor on the estimate.
\begin{theorem}[Topological floor for MAME] \label{thm:MAMEU}
Let $s$ be a non-goal state with finite $h^*(s)$ in an undirected graph whose edges all have cost $c_0>0$, and write $\suc(s)=\{s_1,\ldots,s_m\}$. Then the successors partition into exactly three classes: $k\geq1$ of them satisfy $h^*(s_i)=h^*(s)-c_0$, some $j$ with $0\leq j\leq m-k$ satisfy $h^*(s_i)=h^*(s)$, and the remaining $m-k-j$ satisfy $h^*(s_i)=h^*(s)+c_0$. Assume $h_{\theta^-}(s_i)$ is integrable and $\mathbb{E}[h_{\theta^-}(s_i)]=h^*(s_i)$ for every successor $s_i$. Then
\[
\mathbb{E}[h_M(s)]
\;\geq\;
\mathbb{E}[h_{AVG}(s)]
=
h^*(s)-\tfrac{2k+j}{m}c_0.
\]
\end{theorem}
\begin{proof}[Proof sketch]
Every $h^*$ value is an integer multiple of $c_0$, and the two triangle inequalities across the undirected edge $\{s,s_i\}$ force $|h^*(s_i)-h^*(s)|\leq c_0$, so the three classes are exhaustive; the first step of a shortest path from $s$ supplies a successor with $h^*(s_i)=h^*(s)-c_0$, so $k\geq1$. Since $h_M=\max(h_B,h_{AVG})$, the pointwise inequality $h_M(s)\geq h_{AVG}(s)$ gives $\mathbb{E}[h_M(s)]\geq\mathbb{E}[h_{AVG}(s)]$. Per-successor unbiasedness and linearity of expectation then replace each estimated successor value in $h_{AVG}$ with its true value, and substituting the three classes evaluates the floor exactly. See the technical appendix.
\end{proof}

Because the classes are forced rather than assumed, the floor applies at \emph{every} non-goal state. Bounding $2k+j\leq2m$ then removes the topology entirely.

\begin{corollary}[Universal bound] \label{cor:mame_universal}
Under the assumptions of Theorem~\ref{thm:MAMEU},
$h^*(s)-\mathbb{E}[h_M(s)]\leq 2c_0$ at every non-goal state.
\end{corollary}

This is the contrast we set out to establish. Standard Bellman's expected underestimation grows with the number of near-tied successors, reaching $\sigma\sqrt{2\log m}$ in the tied Gaussian case, so it is unbounded in both the estimator noise $\sigma$ and the branching factor $m$. MAME's is capped at $2c_0$ regardless of either.

\smallskip \noindent \textbf{Example.} Our sliding-tile implementation, following DeepCubeA, always generates $m=4$ successors with unit costs and realizes an inapplicable move as a self-loop, which joins the $j$ class. With the blank in the interior, $j=0$, and if one move steps toward the goal then $k=1$ and the floor is $h^*(s)-\tfrac{2}{4}c_0=h^*(s)-0.5$. With the blank in a corner two moves are self-loops, so $j=2$ and the floor is $h^*(s)-1$. Both sit inside the universal $2c_0=2$ bound, and neither depends on the error variance or on sibling-error correlation.

\section{Empirical Evaluation}\label{sec:Evaluation}
\begin{figure}[tb]
    \centering
    \begin{subfigure}{0.49\columnwidth}
        \includegraphics[width=\linewidth]{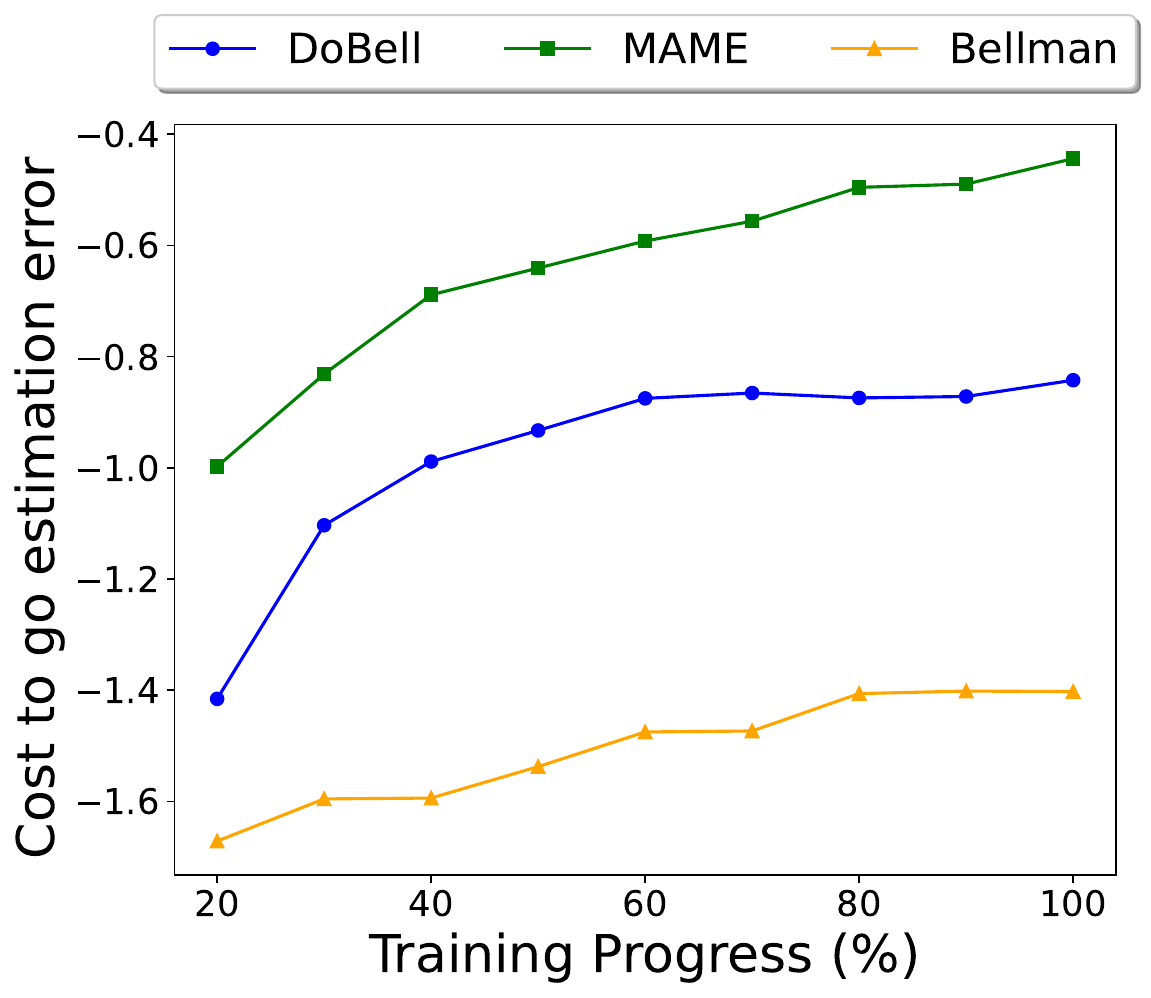}
        \caption{Accuracy over training}
        \label{fig:q1res:prosses}
    \end{subfigure}
    \begin{subfigure}{0.49\columnwidth}
        \includegraphics[width=\linewidth]{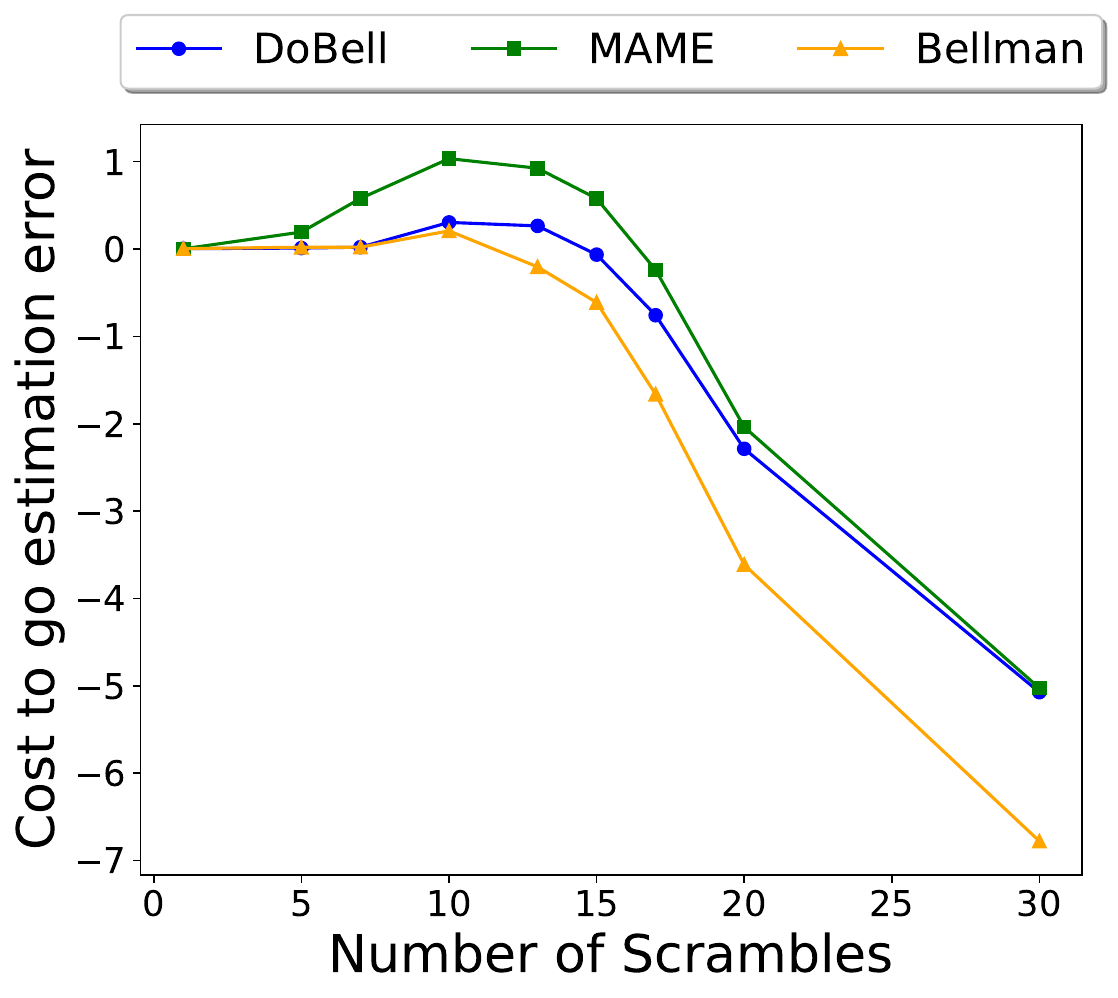}
        \caption{Accuracy by scramble depth}
        \label{fig:q1res:final}
    \end{subfigure}
    \caption{Heuristic accuracy on the Rubik's Cube. The $y$-axis is the estimation error (bias); zero is the perfect heuristic.}
    \label{fig:res:underestimation}
\end{figure}

We evaluate two questions. \textbf{Q1 (Accuracy):} do DoBell and MAME yield more accurate estimates than standard Bellman? \textbf{Q2 (Search efficiency):} does this translate into faster search with fewer generated nodes?

\smallskip \noindent \textbf{Setup.} We integrated DoBell and MAME into DeepCubeA and evaluated on three domains and four benchmarks: the Rubik's Cube, the Sliding Tile Puzzle (STP, $N \in \{15,35\}$), and Lights Out ($7\times7$). Their branching factors span an order of magnitude: $m=12$ quarter turns on the Cube, $m=4$ on the STP (inapplicable moves become self-loops), and $m=49$ toggles on Lights Out. We fixed network architecture, hyperparameters, and training seeds (3 seeds per experiment) across all methods to isolate the backup operator, and compare against the standard DeepCubeA baseline, for the reasons given in Section~\ref{sec:underestimation}'s discussion of related enhancements. Full details are in the technical appendix.

\subsection{Heuristic Accuracy (Q1)}
Figure~\ref{fig:res:underestimation} reports the bias of the online network, $e(s)=h_\theta(s)-h^*(s)$, on the Rubik's Cube (negative means underestimation); this is the error of the deployed heuristic, whereas $\epsilon_i$ in Section~\ref{sec:underestimation} is the error of the target network supplying the backup. DoBell and MAME start closer to zero and converge faster. Over training, DoBell improves its average bias from $-1.42$ to $-0.84$ and MAME from $-1.00$ to $-0.44$, while standard Bellman moves only from $-1.67$ to $-1.40$. Against that baseline the final estimates carry $40.0\%$ and $68.6\%$ less underestimation, and Bellman ends training with a more severe bias than either operator shows at $20\%$ of training. By depth (Figure~\ref{fig:q1res:final}), at $k=30$ DoBell underestimates by $5.07$ against Bellman's $6.78$ ($25.2\%$ less) and MAME by $5.03$, with slight overestimation for very small $k$.

\begin{table}[tb]
    \centering
    \caption{Learned heuristic magnitude by method. Each method's holdout-set average is computed per seed; AVG, STD, MIN, and MAX are then taken over the three seeds. Where $h^*$ is intractable, higher averages are consistent with less underestimation but can also reflect overestimation.}
    \label{tab:heuristic-estimation}
    \footnotesize
    \setlength{\tabcolsep}{4pt}
        \begin{tabular}{llcccc}
         \toprule
         \textbf{Domain} & \textbf{Method} & \textbf{AVG} & \textbf{STD} & \textbf{MIN} & \textbf{MAX} \\
         \midrule
         \multirow{3}{*}{Rubik's Cube}
                        & DoBell  & 15.47 & 0.01 & 15.46 & 15.49 \\
                        & MAME    & 15.36 & 0.23 & 15.16 & 15.68 \\
                        & Bellman & 13.51 & 0.07 & 13.45 & 13.61 \\
         \midrule
        \multirow{3}{*}{15-Tile}
                        & DoBell  & 51.80 & 0.92 & 50.50 & 52.51 \\
                        & MAME    & 53.35 & 0.80 & 52.58 & 54.45 \\
                        & Bellman & 49.38 & 1.92 & 46.69 & 51.09 \\
         \midrule
        \multirow{3}{*}{35-Tile}
                        & DoBell  & 142.38 & 0.32 & 141.93 & 142.62 \\
                        & MAME    & 152.63 & 0.55 & 151.93 & 153.26 \\
                        & Bellman & 142.09 & 0.93 & 140.99 & 143.27 \\
         \midrule
        \multirow{3}{*}{Lights Out}
                        & DoBell  & 20.29 & 0.03 & 20.27 & 20.33 \\
                        & MAME    & 20.38 & 0.20 & 20.12 & 20.61 \\
                        & Bellman & 20.16 & 0.21 & 19.87 & 20.33 \\
         \bottomrule
        \end{tabular}
\end{table}

\begin{figure*}[tbp]
    \centering
    \begin{subfigure}{0.225\textwidth}
        \includegraphics[width=\linewidth]{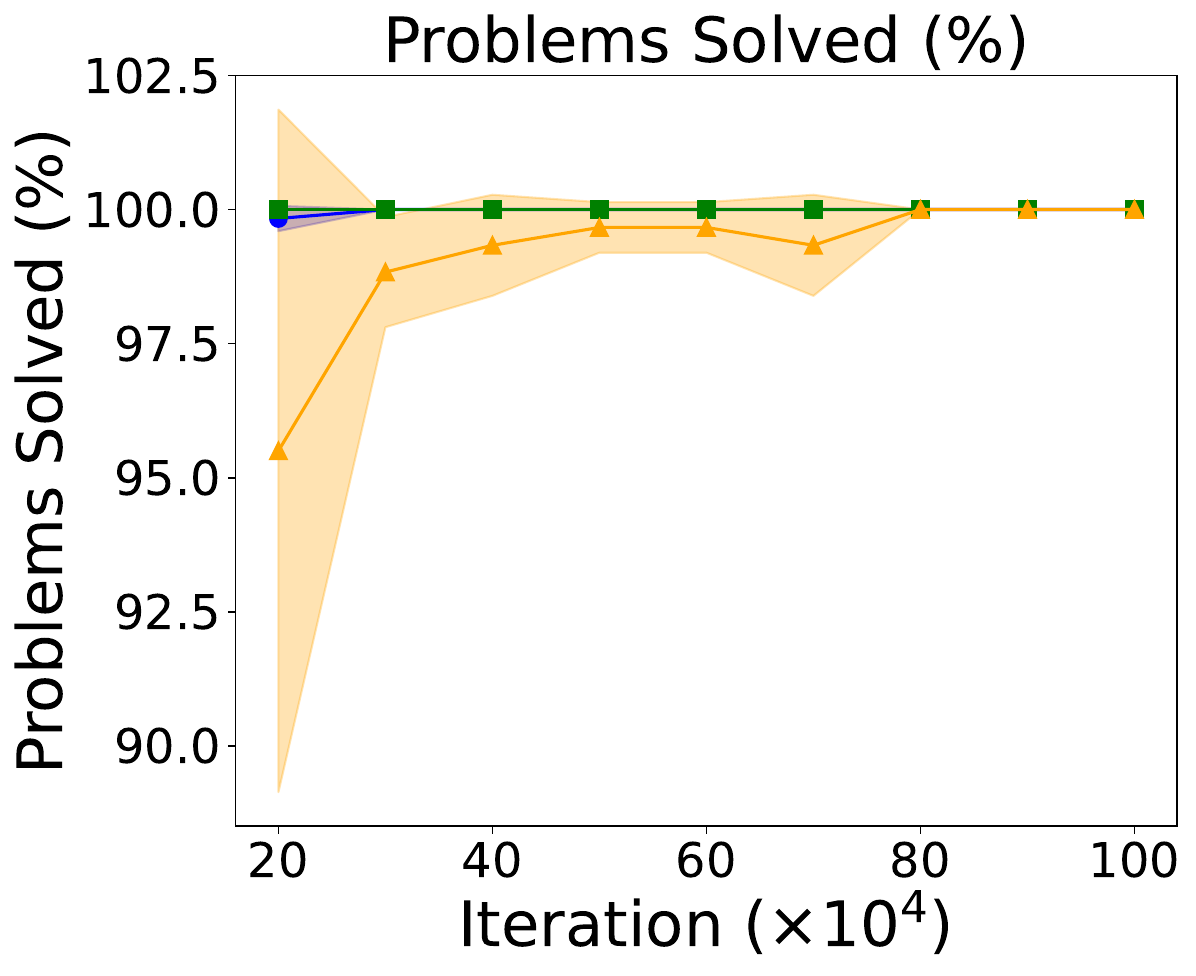}
        \caption{Rubik's Cube}
    \end{subfigure}
    \hfill
    \begin{subfigure}{0.225\textwidth}
        \includegraphics[width=\linewidth]{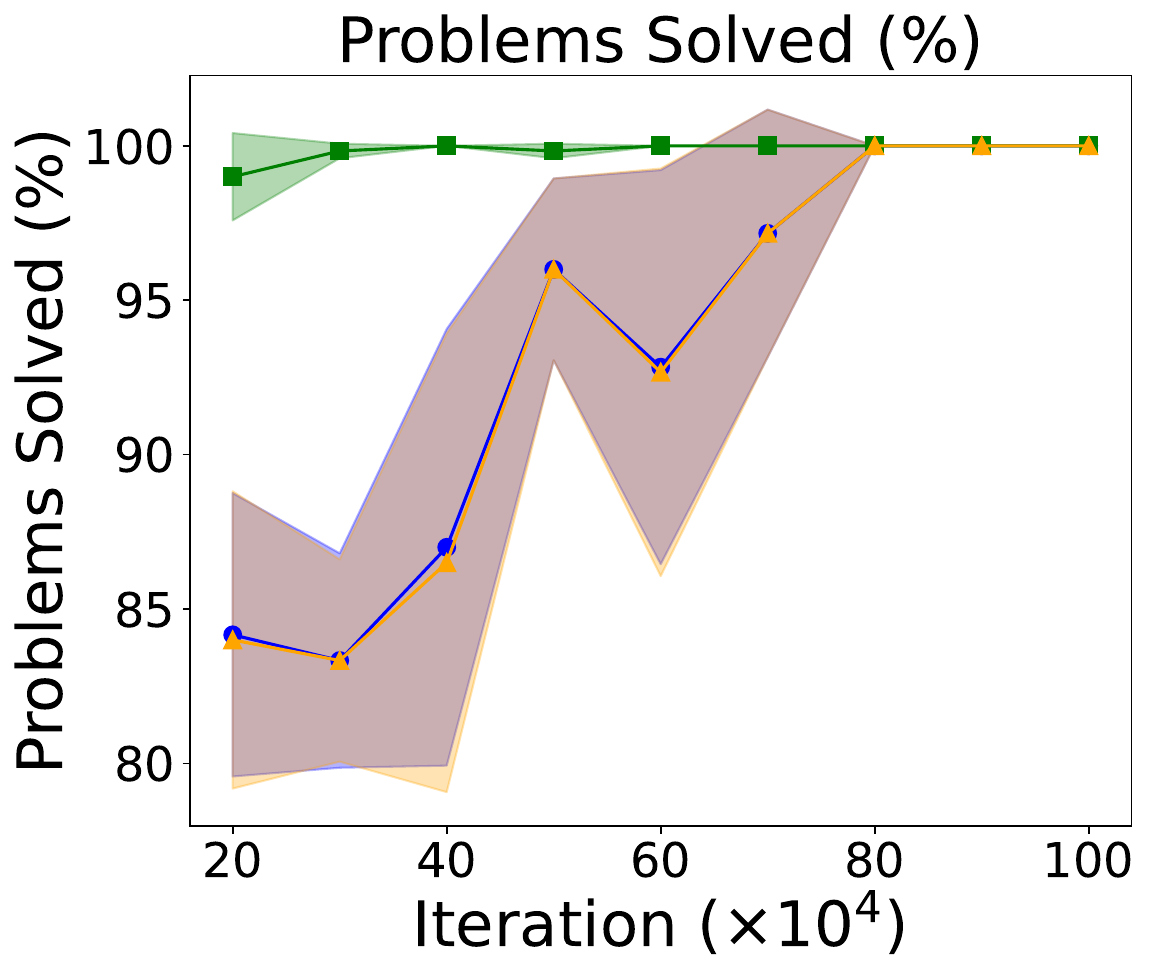}
        \caption{Lights Out}
    \end{subfigure}
    \hfill
    \begin{subfigure}{0.225\textwidth}
        \includegraphics[width=\linewidth]{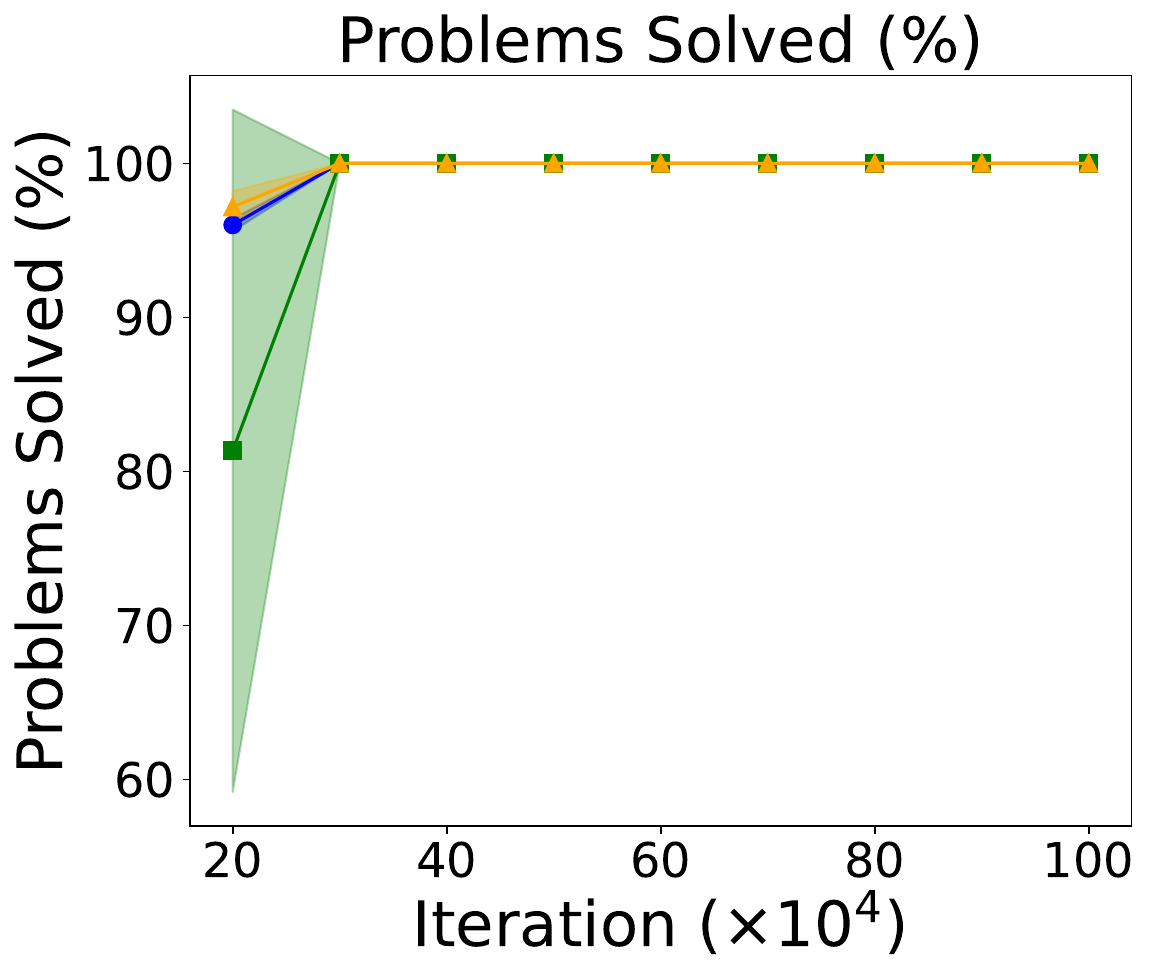}
        \caption{15-Tile}
    \end{subfigure}
    \hfill
    \begin{subfigure}{0.225\textwidth}
        \includegraphics[width=\linewidth]{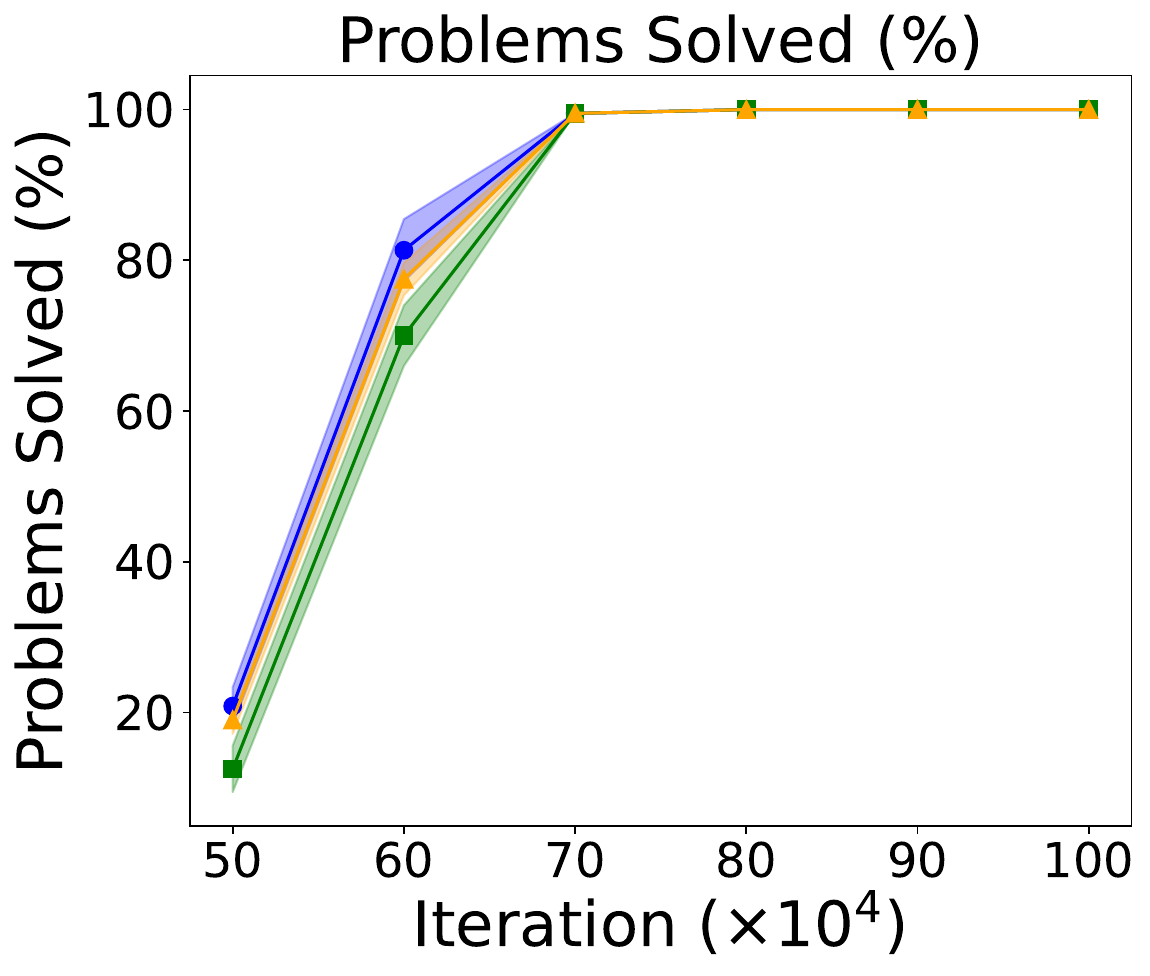}
        \caption{35-Tile}
    \end{subfigure}
    \caption{Percentage of holdout instances solved over training (200 instances, 3 seeds; shading is $\pm1$ std). DoBell and MAME reach full coverage far earlier than standard Bellman.}
    \label{fig:res:solved}
\end{figure*}

\begin{figure*}[tbp]
    \centering
    \begin{subfigure}{0.225\textwidth}
        \includegraphics[width=\linewidth]{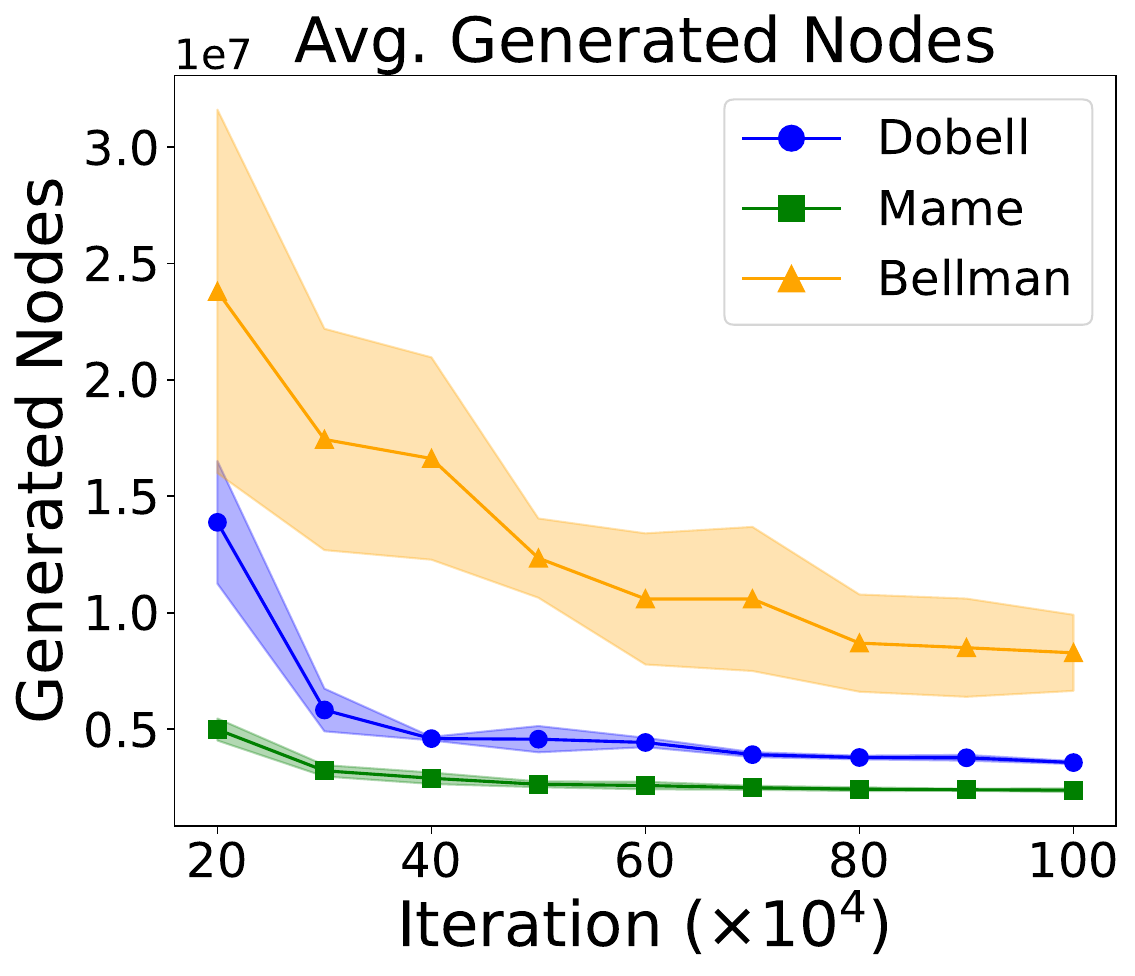}
        \caption{Rubik's Cube}
    \end{subfigure}
    \hfill
    \begin{subfigure}{0.225\textwidth}
        \includegraphics[width=\linewidth]{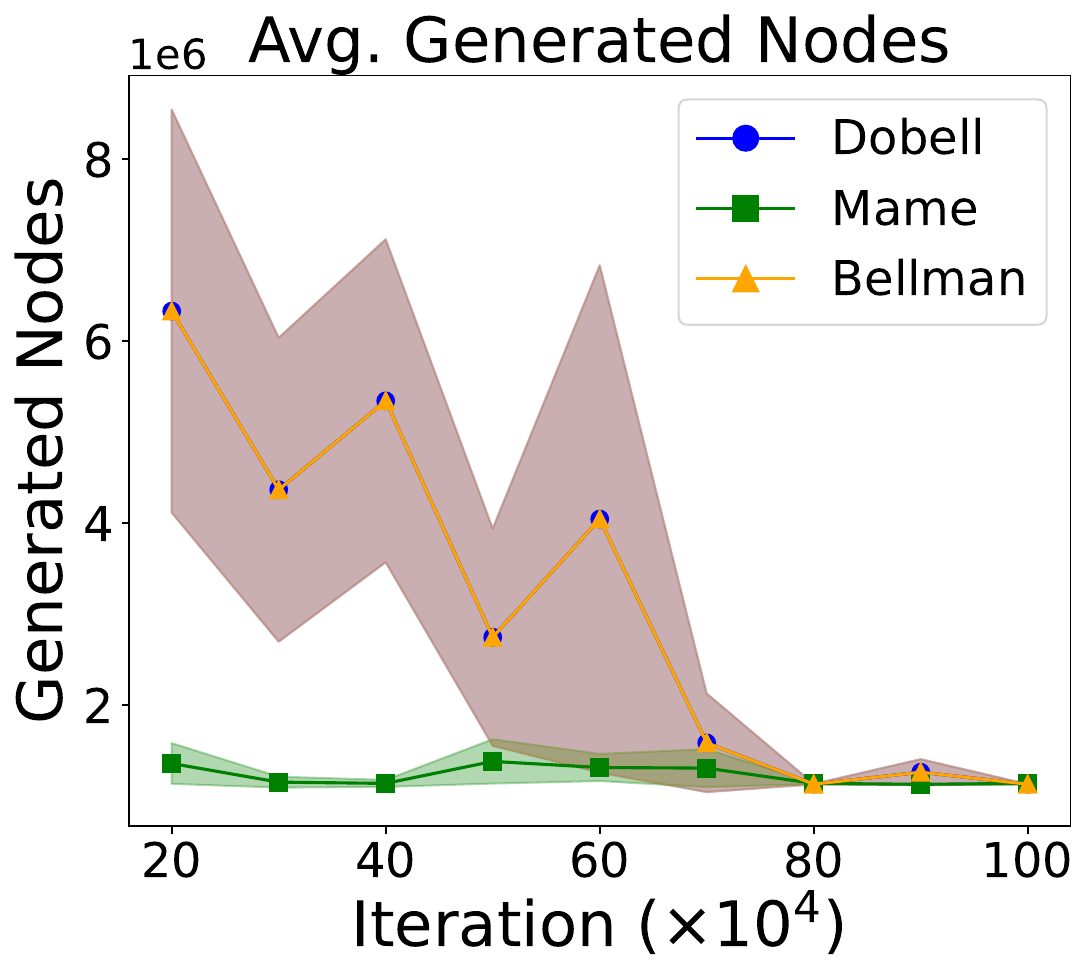}
        \caption{Lights Out}
    \end{subfigure}
    \hfill
    \begin{subfigure}{0.225\textwidth}
        \includegraphics[width=\linewidth]{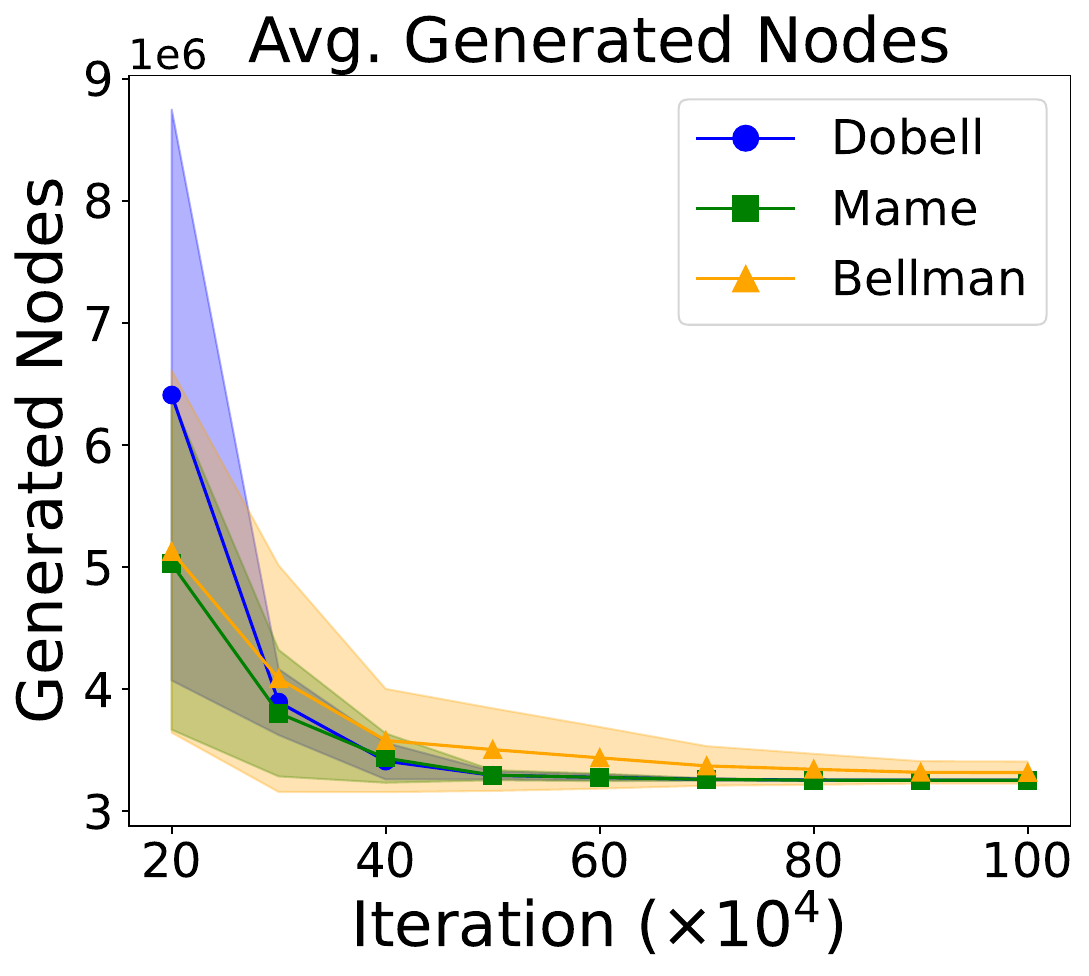}
        \caption{15-Tile}
    \end{subfigure}
    \hfill
    \begin{subfigure}{0.225\textwidth}
        \includegraphics[width=\linewidth]{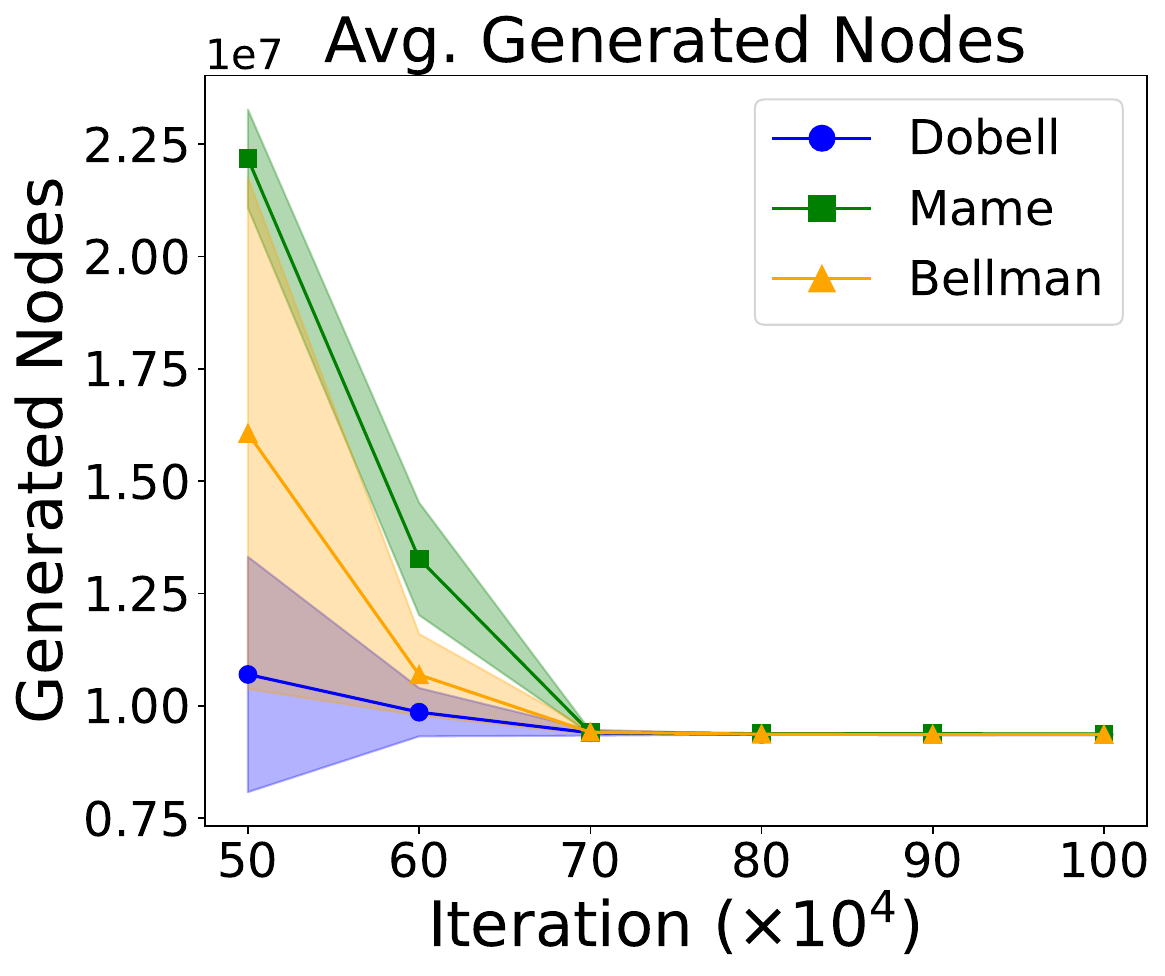}
        \caption{35-Tile}
    \end{subfigure}
    \caption{Average generated nodes over training (averaged over instances solved by all methods). Lower is better.}
    \label{fig:res:nodes}
\end{figure*}

Because exact $h^*$ is intractable in general, Table~\ref{tab:heuristic-estimation} reports learned-heuristic magnitude as an indirect proxy. DoBell and MAME return higher averages on the Cube and 15-STP, MAME is markedly higher on 35-STP ($152.63$ vs.\ $142.09$), and all methods are comparable on Lights Out. These magnitudes are consistent with mitigated downward bias, though without exact $h^*$ they cannot separate reduced underestimation from overestimation.

\subsection{Search Efficiency (Q2)}
We evaluate checkpoints with Batch Weighted \astar (BWAS, \citealp{agostinelli2019solving}), a variant of weighted \astar that expands a batch of $B$ states per iteration to maximize GPU utilization, prioritizing nodes by $f(n)=\lambda g(n)+h(n)$, where $\lambda$ trades off solution quality against effort ($\lambda=1$ is \astar, $\lambda=0$ is greedy search). We run each fully-trained checkpoint on 200 holdout instances with DeepCubeA's settings (10-minute limit, 50GB RAM per instance). Because all methods share the network architecture, per-node evaluation cost is identical, so fewer generated nodes means less GPU work; we therefore report node generations as the primary efficiency metric, along with solution length and solve rate over the course of training. Node generations are the dominant but not the only cost, so we do not read them as an exact wall-clock ratio.

\textbf{Rubik's Cube (Figures~\ref{fig:res:solved},~\ref{fig:res:nodes}, leftmost).} The Cube shows the largest relative shortfall in baseline heuristic magnitude (Table~\ref{tab:heuristic-estimation}) and the largest gains. Standard Bellman needs $80\%$ of training to solve all test instances; DoBell and MAME reach near-perfect solve rates ($99.8\%$ and $100\%$) at just $20\%$ of training, a $4\times$ speedup in convergence. At the fully-trained checkpoint they generate $3.57$M and $2.38$M nodes against Bellman's $8.28$M, reductions of $2.3\times$ and $3.5\times$, at average solution lengths of $21.6$ and $21.7$ against Bellman's $21.7$, so the pruning gain is not paid for in solution quality. Their search costs are also more stable across seeds, and the gap is starkest on the hardest instances, where the per-instance counts show Bellman requiring orders of magnitude more generations to close the same problem (Section~\ref{app:quality}).

\textbf{Lights Out (second panels).} With $m=49$, Lights Out has by far the largest successor set in our evaluation, yet the smallest baseline bias (Table~\ref{tab:heuristic-estimation}): exactly the dissociation Theorem~\ref{thm:underest} predicts, since what drives the bias is the number of successors whose gaps are small relative to differential error, not the raw count. MAME still improves early-stage stability, solving $99.8\%$ of instances by $30\%$ of training versus Bellman's $80\%$, and at the tightest weight tested it reduces node generations by $2.0$--$3.1\times$. DoBell instead tracks the baseline almost exactly here. DeepCubeA copies $\theta$ into $\theta^-$ whenever the training loss falls below a fixed threshold, and in Lights Out the target values are small enough that the loss stays below it for essentially the whole run, so the near-continuous copying keeps $\theta$ close to $\theta^-$. Exact equality, with the same tie-breaking, makes DoBell identical to standard Bellman, so the tracking is the behavior Theorem~\ref{thm:DBU} predicts as decoupling vanishes. This is the case MAME is designed for, and it delivers.

\textbf{Sliding Tile Puzzle (third and fourth panels).} With $m=4$ and few near-ties, the STP is the regime in which Theorem~\ref{thm:underest} predicts the least bias to correct, and standard Bellman is correspondingly competitive. MAME converges more slowly here, as its slight overestimation near the goal is more consequential when the baseline bias is small, but it matches the baseline's final performance; DoBell marginally outpaces Bellman on 35-STP. The gap opens under tighter search budgets that stress heuristic quality: on 15-STP with $B=100$ and $\lambda=0.8$, DoBell generates $24.2$k nodes and MAME $20.1$k against Bellman's $106.4$k, a $4.4\times$ and $5.3\times$ reduction.

\textbf{Robustness across search configurations.} To test whether these results depend on a single operating point, we swept the BWAS batch size $B$ and weight $\lambda$ over $20$ configurations per benchmark, $15$ for Lights Out (heatmaps and per-cell accounting in Section~\ref{app:heatmaps}). On the Cube the ranking is uniform: both operators generate fewer nodes and solve at least as many instances as Bellman in every configuration, and the margin grows as the search tightens: at $\lambda=0.8$ Bellman solves $65$--$78\%$ of instances while MAME solves $100\%$, with reductions up to $13.9\times$. On 15-STP, MAME wins all $20$ configurations, by up to $17.1\times$, and DoBell $15$; in three of the remaining five DoBell returns a shorter solution instead, and neither operator ever returns a longer solution than Bellman. On 35-STP the three agree within $1\%$ once $B\geq100$, where the batch rather than the heuristic sets the node count, so the benchmark is a tie. On Lights Out the advantage concentrates at large $\lambda$, where MAME generates $2.0$--$3.1\times$ fewer nodes at identical solution length; at $\lambda\leq0.2$ with small batches Bellman is more efficient, in the regime where all three already solve every instance cheaply. Because the operators change only the training target, they add no inference-time overhead, and the sole training cost is one extra forward pass per target.

\section{Discussion and Conclusion}\label{sec:Discussion}
\smallskip \noindent \textbf{Why not a scalar correction?} Rescaling the heuristic (as in Weighted \astar) is intuitive but flawed: choosing the scalar requires ground-truth optimal costs, defeating autonomous learning; a static scalar cannot track training-variance fluctuations; and one global scalar cannot correct depth-dependent bias (Section~\ref{sec:underestimation}). Correcting the bias inside the backup avoids expert data and tuning.

\smallskip \noindent \textbf{Limitations.} MAME assumes reversible actions; extending it to directed graphs via estimated reverse costs (front-to-front heuristics \citep{f2f} or UVFAs \citep{schaul2015universal}) is open. All three bias results assume per-successor unbiasedness, and Theorem~\ref{thm:MAMEU} additionally assumes uniform edge costs; systematic approximation error can change the bias direction. Theorem~\ref{thm:DBU} further needs the target errors to be independent of the selected successor, which target-network copying violates in practice, as Lights Out shows. Theorems~\ref{thm:underest} and~\ref{thm:MAMEU} characterize a single backup, and Theorem~\ref{thm:mame_converge}'s admissibility argument is tabular: under function approximation MAME can overestimate near the goal, as 35-STP shows. Results are averaged over three seeds without significance testing on the standard DeepCubeA suite. Within that scope the pathology and the gains are consistent across every configuration we tested.

\smallskip \noindent \textbf{Conclusion.} We identify and mitigate the expected selection bias the \texttt{min} operator induces in Bellman-based deep learning: a uniform value shift that leaves an RL policy unchanged materially impairs magnitude-sensitive search. DoBell decouples selection from evaluation, replacing the downward bias with one bounded by the successor-cost gap; MAME enforces an expected floor no estimator-noise distribution can breach, capped at twice the edge cost. On the Cube they reduce measured underestimation by $40\%$ and $69\%$ and node generations by $2.3\times$ and $3.5\times$, reaching in $20\%$ of training what the baseline needs $80\%$ to reach, at no inference cost. Future work includes robust aggregators for MAME, estimated reverse costs for directed graphs, and systematic error models.

\bibliography{refs}

\begin{thebibliography}{35}
\providecommand{\natexlab}[1]{#1}

\bibitem[{Agostinelli et~al.(2019)Agostinelli, McAleer, Shmakov, and
  Baldi}]{agostinelli2019solving}
Agostinelli, F.; McAleer, S.; Shmakov, A.; and Baldi, P. 2019.
\newblock Solving the {R}ubik's cube with deep reinforcement learning and
  search.
\newblock \emph{Nat. Mach. Intell.}, 1(8): 356--363.

\bibitem[{Agostinelli et~al.(2020)Agostinelli, McAleer, Shmakov, and
  Baldi}]{deepcubeagithub}
Agostinelli, F.; McAleer, S.; Shmakov, A.; and Baldi, P. 2020.
\newblock DeepCubeA.
\newblock \url{https://github.com/forestagostinelli/DeepCubeA}.

\bibitem[{Agostinelli et~al.(2024)Agostinelli, Shperberg, Shmakov, McAleer,
  Fox, and Baldi}]{agostinelli2021search}
Agostinelli, F.; Shperberg, S.~S.; Shmakov, A.; McAleer, S.; Fox, R.; and
  Baldi, P. 2024.
\newblock $Q^*$ Search: Heuristic Search with Deep Q-Networks.
\newblock In \emph{{ICAPS} {PRL} Workshop}.

\bibitem[{Bellman(1957)}]{bellman1957dynamic}
Bellman, R. 1957.
\newblock \emph{Dynamic Programming}.
\newblock Princeton University Press.

\bibitem[{Bertsekas and Tsitsiklis(1996)}]{bertsekas1996neuro}
Bertsekas, D.~P.; and Tsitsiklis, J.~N. 1996.
\newblock \emph{Neuro-dynamic programming}.
\newblock Athena Scientific.
\newblock ISBN 1-886529-10-8.

\bibitem[{Bonet and Geffner(2001)}]{bonet2001planning}
Bonet, B.; and Geffner, H. 2001.
\newblock Planning as heuristic search.
\newblock \emph{Artificial Intelligence}, 129(1-2): 5--33.

\bibitem[{Chen et~al.(2020)Chen, Li, Dai, and Song}]{chen2020retro}
Chen, B.; Li, C.; Dai, H.; and Song, L. 2020.
\newblock Retro*: learning retrosynthetic planning with neural guided {A}*
  search.
\newblock In \emph{ICML}, 1608--1616. PMLR.

\bibitem[{Chrestien et~al.(2021)Chrestien, Pevn{\'{y}}, Komenda, and
  Edelkamp}]{abs-2112-01918}
Chrestien, L.; Pevn{\'{y}}, T.; Komenda, A.; and Edelkamp, S. 2021.
\newblock Heuristic Search Planning with Deep Neural Networks using Imitation,
  Attention and Curriculum Learning.
\newblock \emph{CoRR}, abs/2112.01918.

\bibitem[{Culberson and Schaeffer(1998)}]{culberson1998pattern}
Culberson, J.~C.; and Schaeffer, J. 1998.
\newblock Pattern databases.
\newblock \emph{Computational Intelligence}, 14(3): 318--334.

\bibitem[{de~Champeaux and Sint(1977)}]{f2f}
de~Champeaux, D.; and Sint, L. 1977.
\newblock An improved bidirectional heuristic search algorithm.
\newblock \emph{Journal of the ACM (JACM)}, 24(2): 177--191.

\bibitem[{Edelkamp and Schr{\"{o}}dl(2012)}]{Edelkamp12}
Edelkamp, S.; and Schr{\"{o}}dl, S. 2012.
\newblock \emph{Heuristic Search - Theory and Applications}.
\newblock Academic Press.

\bibitem[{Eysenbach, Salakhutdinov, and Levine(2019)}]{eysenbach2019search}
Eysenbach, B.; Salakhutdinov, R.; and Levine, S. 2019.
\newblock Search on the Replay Buffer: Bridging Planning and Reinforcement
  Learning.
\newblock In \emph{{NeurIPS}}, 15220--15231.

\bibitem[{Ferber, Helmert, and Hoffmann(2020)}]{FerberH020}
Ferber, P.; Helmert, M.; and Hoffmann, J. 2020.
\newblock Neural Network Heuristics for Classical Planning: {A} Study of
  Hyperparameter Space.
\newblock In \emph{{ECAI}}, volume 325, 2346--2353.

\bibitem[{Gumbel(1958)}]{gumbel1958statistics}
Gumbel, E.~J. 1958.
\newblock \emph{Statistics of extremes}.
\newblock Columbia university press.

\bibitem[{Hadar, Agostinelli, and Shperberg(2026)}]{lhbl}
Hadar, G.; Agostinelli, F.; and Shperberg, S.~S. 2026.
\newblock Beyond Single-Step Updates: Reinforcement Learning of Heuristics with
  Limited-Horizon Search.
\newblock In \emph{{AAAI}}, 36955--36963. {AAAI} Press.

\bibitem[{Hart, Nilsson, and Raphael(1968)}]{hart1968formal}
Hart, P.~E.; Nilsson, N.~J.; and Raphael, B. 1968.
\newblock A Formal Basis for the Heuristic Determination of Minimum Cost Paths.
\newblock \emph{{IEEE} Trans. Syst. Sci. Cybern.}, 4(2): 100--107.

\bibitem[{McAleer et~al.(2019)McAleer, Agostinelli, Shmakov, and
  Baldi}]{deepcube}
McAleer, S.; Agostinelli, F.; Shmakov, A.; and Baldi, P. 2019.
\newblock Solving the {R}ubik's Cube with Approximate Policy Iteration.
\newblock In \emph{ICLR}.

\bibitem[{Muppasani et~al.(2023)Muppasani, Pallagani, Srivastava, and
  Agostinelli}]{muppasani2023solving}
Muppasani, B.; Pallagani, V.; Srivastava, B.; and Agostinelli, F. 2023.
\newblock On Solving the {R}ubik's Cube with Domain-Independent Planners Using
  Standard Representations.
\newblock \emph{CoRR}, abs/2307.13552.

\bibitem[{Pohl(1970)}]{pohl1970heuristic}
Pohl, I. 1970.
\newblock Heuristic search viewed as path finding in a graph.
\newblock \emph{Artificial intelligence}, 1(3-4): 193--204.

\bibitem[{Rokicki(2016)}]{tomasrokickicode}
Rokicki, T. 2016.
\newblock cube20.
\newblock \url{https://github.com/rokicki/cube20src}.

\bibitem[{Rokicki et~al.(2014)Rokicki, Kociemba, Davidson, and
  Dethridge}]{rokicki2014diameter}
Rokicki, T.; Kociemba, H.; Davidson, M.; and Dethridge, J. 2014.
\newblock The diameter of the {R}ubik's Cube group is twenty.
\newblock \emph{SIAM Review}, 56(4): 645--670.

\bibitem[{Samadi et~al.(2008)Samadi, Siabani, Felner, and
  Holte}]{samadi2008compressing}
Samadi, M.; Siabani, M.; Felner, A.; and Holte, R. 2008.
\newblock Compressing Pattern Databases with Learning.
\newblock In \emph{{ECAI}}, volume 178 of \emph{Frontiers in Artificial
  Intelligence and Applications}, 495--499. {IOS} Press.

\bibitem[{Schaul et~al.(2015)Schaul, Horgan, Gregor, and
  Silver}]{schaul2015universal}
Schaul, T.; Horgan, D.; Gregor, K.; and Silver, D. 2015.
\newblock Universal value function approximators.
\newblock In \emph{ICML}, 1312--1320.

\bibitem[{Schmidhuber(2015)}]{schmidhuber2015deep}
Schmidhuber, J. 2015.
\newblock Deep learning in neural networks: An overview.
\newblock \emph{Neural networks}, 61: 85--117.

\bibitem[{Shen, Trevizan, and Thi{\'{e}}baux(2020)}]{ShenTT20}
Shen, W.; Trevizan, F.~W.; and Thi{\'{e}}baux, S. 2020.
\newblock Learning Domain-Independent Planning Heuristics with Hypergraph
  Networks.
\newblock In \emph{{ICAPS}}, 574--584. {AAAI} Press.

\bibitem[{Stern et~al.(2019)Stern, Sturtevant, Felner, Koenig, Ma, Walker, Li,
  Atzmon, Cohen, Kumar, Bart{\'{a}}k, and Boyarski}]{SternSFK0WLA0KB19}
Stern, R.; Sturtevant, N.~R.; Felner, A.; Koenig, S.; Ma, H.; Walker, T.~T.;
  Li, J.; Atzmon, D.; Cohen, L.; Kumar, T. K.~S.; Bart{\'{a}}k, R.; and
  Boyarski, E. 2019.
\newblock Multi-Agent Pathfinding: Definitions, Variants, and Benchmarks.
\newblock In \emph{{SOCS}}, 151--158. {AAAI} Press.

\bibitem[{Sutton and Barto(2018)}]{sutton2018reinforcement}
Sutton, R.~S.; and Barto, A.~G. 2018.
\newblock \emph{Reinforcement learning: An introduction}.
\newblock MIT press.

\bibitem[{Takahashi et~al.(2019)Takahashi, Sun, Tian, and
  Wang}]{TakahashiSTW19}
Takahashi, T.; Sun, H.; Tian, D.; and Wang, Y. 2019.
\newblock Learning Heuristic Functions for Mobile Robot Path Planning Using
  Deep Neural Networks.
\newblock In \emph{{ICAPS}}, 764--772.

\bibitem[{Tian et~al.(2021)Tian, Nair, Ebert, Dasari, Eysenbach, Finn, and
  Levine}]{tianmodel}
Tian, S.; Nair, S.; Ebert, F.; Dasari, S.; Eysenbach, B.; Finn, C.; and Levine,
  S. 2021.
\newblock Model-Based Visual Planning with Self-Supervised Functional
  Distances.
\newblock In \emph{ICLR}.

\bibitem[{Toyer et~al.(2020)Toyer, Thi{\'{e}}baux, Trevizan, and
  Xie}]{ToyerTTX20}
Toyer, S.; Thi{\'{e}}baux, S.; Trevizan, F.~W.; and Xie, L. 2020.
\newblock ASNets: Deep Learning for Generalised Planning.
\newblock \emph{J. Artif. Intell. Res.}, 68: 1--68.

\bibitem[{Turner, Agostinelli, and Fu(2025)}]{turner2025quantum}
Turner, I.; Agostinelli, F.; and Fu, P. 2025.
\newblock Quantum Circuit Synthesis with Deep Reinforcement Learning and
  Heuristic Search.
\newblock In \emph{{ICAPS} {PRL} Workshop}.

\bibitem[{van Hasselt(2010)}]{hasselt2010double}
van Hasselt, H. 2010.
\newblock Double Q-learning.
\newblock In \emph{{NIPS}}, 2613--2621.

\bibitem[{van Hasselt, Guez, and Silver(2016)}]{van2016deep}
van Hasselt, H.; Guez, A.; and Silver, D. 2016.
\newblock Deep Reinforcement Learning with Double Q-Learning.
\newblock In \emph{{AAAI}}, 2094--2100. {AAAI} Press.

\bibitem[{Watkins and Dayan(1992)}]{watkins1992q}
Watkins, C.~J.; and Dayan, P. 1992.
\newblock Q-learning.
\newblock \emph{Machine learning}, 8(3-4): 279--292.

\bibitem[{Wilt and Ruml(2012)}]{wilt2012does}
Wilt, C.~M.; and Ruml, W. 2012.
\newblock When does weighted A* fail?
\newblock In \emph{SOCS}, 137--144.

\end{thebibliography}

\clearpage
\appendix
\onecolumn
  \begin{center}
    \LARGE \textbf{Supplementary Material} \\
    \vspace{0.5em}
    \Large \textbf{\ptitle}
    \vspace{2em}
  \end{center}
This appendix provides the full proofs of Theorems~\ref{thm:underest}--\ref{thm:MAMEU}, the derivation for Corollary~\ref{cor:gaussian_gap}, the complete experimental setup, and the full search-configuration sweep.

\section{Proof of Theorem~\ref{thm:underest}} \label{app:proof_thm1}
\begin{proof}
The goal is to derive the signed bias $\operatorname{Bias}_B(s)=\mathbb{E}[h_B(s)]-h^*(s)$ and characterize when it is negative. By the definitions of $q_i$ and $\epsilon_i$ in Theorem~\ref{thm:underest}, each estimated one-step cost satisfies
\[
c(s,s_i)+h_{\theta^-}(s_i)
=q_i+\epsilon_i.
\]
Since $q_i=q_*+\Delta_i$, Eq.~\ref{eq:bellmanup_fa} can therefore be written as
\[
h_B(s)
=
\min_{1\leq i\leq m}
\left(q_*+\Delta_i+\epsilon_i\right).
\]

Fix $i^*\in\argmin_{1\leq i\leq m} q_i$. For any scalar $a$ and any finite collection of real numbers $x_1,\ldots,x_m$, the identity
\[
a-\min_i x_i=\max_i(a-x_i)
\]
holds because subtracting from the same scalar reverses their order. Apply this identity with $a=q_*+\epsilon_{i^*}$ and $x_i=q_*+\Delta_i+\epsilon_i$. For every realization of the error vector,
\begin{align}
q_*+\epsilon_{i^*}-h_B(s)
&=
\max_{1\leq i\leq m}
\bigl[
\left(q_*+\epsilon_{i^*}\right)
\notag\\
&\qquad
-\left(q_*+\Delta_i+\epsilon_i\right)
\bigr]
\label{eq:app:minmax}\\
&=
\max_{1\leq i\leq m}
\left(\epsilon_{i^*}-\epsilon_i-\Delta_i\right).
\label{eq:app:cancel}
\end{align}
Eq.~\ref{eq:app:minmax} is the minimum--maximum identity just stated, and Eq.~\ref{eq:app:cancel} cancels $q_*$ in every term of the maximum.

Because $i^*$ is optimal, $\Delta_{i^*}=q_{i^*}-q_*=0$. The term indexed by $i=i^*$ is consequently
\[
\epsilon_{i^*}-\epsilon_{i^*}-\Delta_{i^*}=0.
\]
The maximum in the preceding display is therefore non-negative. Removing its zero term and using $(x)_+=\max(x,0)$ gives
\[
\max_{1\leq i\leq m}
\left(\epsilon_{i^*}-\epsilon_i-\Delta_i\right)
=
\left(
\max_{i\neq i^*}
\{\epsilon_{i^*}-\epsilon_i-\Delta_i\}
\right)_+.
\]

Define this non-negative random variable as
\[
M=
\left(
\max_{i\neq i^*}
\{\epsilon_{i^*}-\epsilon_i-\Delta_i\}
\right)_+.
\]
For every realization, $\Delta_i\geq0$ implies
\[
0
\leq M
\leq
|\epsilon_{i^*}|+\max_{1\leq i\leq m}|\epsilon_i|
\leq
|\epsilon_{i^*}|+\sum_{i=1}^{m}|\epsilon_i|.
\]
The final expression has finite expectation because every error is integrable. Hence $M$ is integrable and $\mathbb{E}[M]$ is well-defined. Rearranging the pointwise identity gives $h_B(s)=q_*+\epsilon_{i^*}-M$, and taking expectations yields
\begin{align}
\mathbb{E}[h_B(s)]
&=
q_*+\mathbb{E}[\epsilon_{i^*}]-\mathbb{E}[M]
\label{eq:app:linearity}\\
&=
q_*-\mathbb{E}[M],
\label{eq:app:zeromean}
\end{align}
where Eq.~\ref{eq:app:linearity} is linearity of expectation and Eq.~\ref{eq:app:zeromean} uses $\mathbb{E}[\epsilon_{i^*}]=0$. Because $q_*=h^*(s)$, subtracting $h^*(s)$ from both sides gives the signed bias
\[
\operatorname{Bias}_B(s)
=
\mathbb{E}[h_B(s)]-h^*(s)
=
-\mathbb{E}[M]
\;\leq\;
0,
\]
where the last inequality holds because $M\geq0$. Equivalently, the expected-underestimation magnitude defined after the theorem satisfies $U_B(s)=-\operatorname{Bias}_B(s)=\mathbb{E}[M]\geq0$.

It remains to verify the strictness condition. A non-negative integrable random variable has positive expectation if and only if it is positive with nonzero probability. By the definition of $M$,
\[
M>0
\quad\Longleftrightarrow\quad
\exists\,i\neq i^*:
\epsilon_{i^*}-\epsilon_i-\Delta_i>0.
\]
Rearranging the final inequality gives
\[
\epsilon_{i^*}-\epsilon_i>\Delta_i.
\]
Therefore $\operatorname{Bias}_B(s)<0$ if and only if this event occurs with positive probability. No step uses independence, identical error distributions, finite variances, or Gaussianity.
\end{proof}

\smallskip \noindent \textbf{Gap-dependent magnitude bounds.}
The theorem gives the exact identity $U_B(s)=\mathbb{E}[M]$. We next bound this magnitude using one competitor at a time. For each $i\neq i^*$, define the pairwise error difference $D_i=\epsilon_{i^*}-\epsilon_i$, the non-negative excess $Z_i=(D_i-\Delta_i)_+$, and its expectation $L_i=\mathbb{E}[Z_i]$. The random variable $M$ in the proof equals $\max_{i\neq i^*}Z_i$. Since all $Z_i$ are non-negative, the following inequalities hold pointwise:
\[
Z_i
\;\leq\;
\max_{j\neq i^*}Z_j
\;\leq\;
\sum_{j\neq i^*}Z_j
\qquad\text{for every }i\neq i^*.
\]
Taking expectations preserves both inequality directions. Maximizing the left-hand expectation over $i$ gives
\[
\max_{i\neq i^*}L_i
\;\leq\;
U_B(s)
\;\leq\;
\sum_{i\neq i^*}L_i.
\]

The quantity $L_i$ can also be written using the upper tail of $D_i$. For any real number $a$,
\[
(D_i-a)_+
=
\int_a^\infty \mathbf{1}\{D_i>t\}\,dt,
\]
where $\mathbf{1}\{\cdot\}$ equals $1$ when its condition holds and $0$ otherwise. The integrand is non-negative, so Tonelli's theorem permits exchanging expectation and integration. Setting $a=\Delta_i$ yields
\[
L_i
=
\int_{\Delta_i}^{\infty}
\Pr(D_i>t)\,dt.
\]
This representation shows directly that only the part of the differential-error distribution above the true gap contributes to underestimation.

\begin{proof}[Proof of Corollary~\ref{cor:gaussian_gap}]
Fix any $i\neq i^*$. The corollary assumes that $\epsilon_{i^*}$ and $\epsilon_i$ have finite second moments and that $D_i$ is Gaussian. The difference $D_i$ has mean zero because both errors have mean zero. Define
\[
\tau_i^2
=
\operatorname{Var}(D_i)
=
\operatorname{Var}(\epsilon_{i^*})
+\operatorname{Var}(\epsilon_i)
-2\operatorname{Cov}(\epsilon_{i^*},\epsilon_i).
\]
If $\tau_i=0$, then $D_i=0$ almost surely and $L_i=0$ because $\Delta_i\geq0$. Now assume $\tau_i>0$, and define $a_i=\Delta_i/\tau_i$. Let
\[
\phi(z)=\frac{1}{\sqrt{2\pi}}e^{-z^2/2}
\quad\text{and}\quad
\overline{\Phi}(a)=\int_a^\infty\phi(z)\,dz
\]
denote the standard normal density and upper-tail distribution, respectively. Direct integration gives
\begin{align}
L_i
&=
\int_{\Delta_i}^{\infty}
(x-\Delta_i)\frac{1}{\tau_i}
\phi\!\left(\frac{x}{\tau_i}\right)\,dx
\label{eq:app:density}\\
&=
\tau_i\!\int_{a_i}^{\infty}\!z\phi(z)\,dz
-\Delta_i\!\int_{a_i}^{\infty}\!\phi(z)\,dz
\label{eq:app:substitute}\\
&=
\tau_i\phi(a_i)-\Delta_i\overline{\Phi}(a_i).
\label{eq:app:mills}
\end{align}
Eq.~\ref{eq:app:density} substitutes the Gaussian density of $D_i$, Eq.~\ref{eq:app:substitute} changes variables to $z=x/\tau_i$ and splits the integral, and Eq.~\ref{eq:app:mills} evaluates the first integral using $\phi'(z)=-z\phi(z)$ and the second by the definition of $\overline{\Phi}$. The boundary term at infinity vanishes because $\lim_{z\to\infty}\phi(z)=0$. If $\Delta_i=0$, then $a_i=0$, $\phi(0)=1/\sqrt{2\pi}$, and hence $L_i=\tau_i/\sqrt{2\pi}$. Since the chosen index $i\neq i^*$ was arbitrary, the formula holds for every competitor. When $m=2$, there is one competitor, so the lower and upper gap-dependent bounds both equal $L_i$.
\end{proof}

\smallskip \noindent \textbf{Equal-value asymptotic and boundary case.}
If all $q_i=q_*$ and the errors are independent with $\epsilon_i\sim N(0,\sigma^2)$, then
\[
U_B(s)
=
-\mathbb{E}\!\left[\min_{1\leq i\leq m}\epsilon_i\right]
\sim
\sigma\sqrt{2\log m}
\quad\text{as }m\to\infty
\]
by the Gaussian extreme-value asymptotic~\citep{gumbel1958statistics}. The growth rate is therefore $\sqrt{\log m}$ in this equal-value independent-error case. In contrast, take $(q_1,q_2)=(1,4)$ and independent errors $\epsilon_1,\epsilon_2\sim\operatorname{Unif}[-1,1]$. Then $\epsilon_1-\epsilon_2\leq2<\Delta_2=3$ for every realization. The strictness event in Theorem~\ref{thm:underest} never occurs, and $\mathbb{E}[h_B(s)]=q_*=1$ despite the positive error variance.

\section{Proof of Theorem~\ref{thm:DBU}} \label{app:proof_thm2}
\begin{proof}
The goal is to compute the expected DoBell target relative to $q_*$. Recall that $I$ is the random selected index, so $s_{next}=s_I$. On the event $I=i$, Eq.~\ref{eq:double_bell_2} and the definition of $\epsilon_i$ give
\begin{align}
h_{DB}(s)
&=
c(s,s_i)+h_{\theta^-}(s_i)
\label{eq:app:db1}\\
&=
c(s,s_i)+h^*(s_i)+\epsilon_i
\label{eq:app:db2}\\
&=
q_i+\epsilon_i,
\label{eq:app:db3}
\end{align}
substituting $s_{next}=s_i$ in Eq.~\ref{eq:app:db1}, the definition of $\epsilon_i$ in Eq.~\ref{eq:app:db2}, and the definition of $q_i$ in Eq.~\ref{eq:app:db3}. Independence of $I$ and the target-error vector implies
\[
\mathbb{E}[\epsilon_i\mid I=i]
=
\mathbb{E}[\epsilon_i]
=0
\]
for every $i$ with $\Pr(I=i)>0$. Taking the conditional expectation of the preceding expression for $h_{DB}(s)$ therefore gives
\[
\mathbb{E}[h_{DB}(s)\mid I=i]=q_i.
\]

Let $\mathcal{I}=\{i\in\{1,\ldots,m\}:\Pr(I=i)>0\}$ be the support of the selected index. Apply the law of total expectation over this finite support:
\begin{align}
\mathbb{E}[h_{DB}(s)]
&=
\sum_{i\in\mathcal{I}}
\Pr(I=i)\,
\mathbb{E}[h_{DB}(s)\mid I=i]
\label{eq:app:tot1}\\
&=
\sum_{i\in\mathcal{I}}\Pr(I=i)\,q_i
\label{eq:app:tot2}\\
&=
\mathbb{E}[q_I]
\;=\;
q_*+\mathbb{E}[\Delta_I].
\label{eq:app:tot3}
\end{align}
Eq.~\ref{eq:app:tot1} conditions on $I$, Eq.~\ref{eq:app:tot2} substitutes the conditional equality just derived, and Eq.~\ref{eq:app:tot3} recognizes the sum as $\mathbb{E}[q_I]$ and applies $q_I=q_*+\Delta_I$. Every gap satisfies $0\leq\Delta_i\leq\max_j\Delta_j$. Hence the selected gap satisfies the same bounds for every realization, and taking expectations gives
\[
0
\leq
\mathbb{E}[h_{DB}(s)]-q_*
=
\mathbb{E}[\Delta_I]
\leq
\max_{1\leq j\leq m}\Delta_j.
\]
The lower bound is attained when DoBell selects an optimal successor almost surely. A positive value represents selection of a suboptimal successor, not bias in evaluating the selected successor.
\end{proof}

\section{Proof of Convergence for MAME (Theorem~\ref{thm:mame_converge})} \label{app:mame_proof}
Let $\mathcal{T}_{MAME} h(s) = \max(\mathcal{T}_B h(s), \mathcal{T}_{AVG} h(s))$ for $s\neq\goal$ (and $0$ at the goal), where $\mathcal{T}_B h(s) = \min_{s'}\{c(s,s')+h(s')\}$ and $\mathcal{T}_{AVG} h(s) = \frac{1}{|\suc(s)|}\sum_{s'}(h(s')-c(s',s))$. Initialize $h^0 \equiv 0$.

\begin{lemma}[Admissibility] \label{lem:adm}
If $h \le h^*$, then $\mathcal{T}_{MAME} h \le h^*$.
\end{lemma}
\begin{proof}
Both parts of the maximum are bounded by $h^*(s)$. For the minimum, $\mathcal{T}_B$ is order-preserving in $h$, so $\mathcal{T}_B h(s) \le \mathcal{T}_B h^*(s) = h^*(s)$, the last equality being the Bellman optimality equation. For the average, the reverse edge $(s',s)$ exists because $G$ is undirected, so $h^*(s') \le c(s',s) + h^*(s)$; hence $h(s')-c(s',s) \le h^*(s')-c(s',s) \le h^*(s)$ for every successor $s'$, and averaging preserves this bound, giving $\mathcal{T}_{AVG} h(s) \le h^*(s)$. The maximum of two quantities that are each $\le h^*(s)$ is $\le h^*(s)$. At the goal both sides are $0$.
\end{proof}

\begin{lemma}[Monotone iterates] \label{lem:mono}
$\mathcal{T}_{MAME}$ is order-preserving, and the iterates $h^{k+1}=\mathcal{T}_{MAME}h^k$ started from $h^0\equiv0$ satisfy $h^k \le h^{k+1} \le h^*$ for every $k$.
\end{lemma}
\begin{proof}
$\mathcal{T}_B$ and $\mathcal{T}_{AVG}$ are order-preserving in $h$, and the pointwise maximum of order-preserving maps is order-preserving, so $\mathcal{T}_{MAME}$ is. For the base case, edge costs are non-negative, so $\mathcal{T}_B h^0(s)=\min_{s'}c(s,s')\ge0=h^0(s)$, and therefore $\mathcal{T}_{MAME}h^0 \ge h^0$. If $h^{k}\ge h^{k-1}$ then applying the order-preserving operator gives $h^{k+1}\ge h^{k}$, so the sequence is non-decreasing by induction. Since $h^0\equiv0\le h^*$, Lemma~\ref{lem:adm} and induction give $h^k\le h^*$ for every $k$.
\end{proof}

\begin{lemma}[Unique admissible fixed point] \label{lem:fix}
$h^*$ is a fixed point of $\mathcal{T}_{MAME}$, and it is the only fixed point $h'$ satisfying $h' \le h^*$.
\end{lemma}
\begin{proof}
$\mathcal{T}_B h^*(s) = h^*(s)$ and $\mathcal{T}_{AVG} h^*(s) \le h^*(s)$ (Lemma~\ref{lem:adm} with $h=h^*$), so $\mathcal{T}_{MAME} h^* = h^*$.

For uniqueness, let $h'\le h^*$ be a fixed point and suppose the disagreement set $D=\{s : h'(s)\neq h^*(s)\}$ is non-empty. Since $V$ is finite, we may choose $s\in D$ minimizing $h'$ over $D$. Being a fixed point, $h'(s)=\max(\mathcal{T}_Bh'(s),\mathcal{T}_{AVG}h'(s))\ge \mathcal{T}_B h'(s) = c(s,s^\dagger)+h'(s^\dagger)$, where $s^\dagger \in \argmin_{s'}\{c(s,s')+h'(s')\}$. Two cases are exhaustive.

If $h'(s^\dagger)\ge h'(s)$, then $h'(s) \ge c(s,s^\dagger)+h'(s^\dagger) \ge c(s,s^\dagger)+h'(s) > h'(s)$, since $c(s,s^\dagger)>0$ by strict positivity of the edge costs. This is a contradiction.

Otherwise $h'(s^\dagger)<h'(s)$. By the minimality of $h'(s)$ over $D$, the state $s^\dagger$ cannot lie in $D$, so $h'(s^\dagger)=h^*(s^\dagger)$. Then
\[
h'(s) \;\ge\; c(s,s^\dagger)+h^*(s^\dagger) \;\ge\; h^*(s),
\]
the second inequality being the triangle inequality for $h^*$ across the edge $(s,s^\dagger)$. Combined with the hypothesis $h'\le h^*$ this forces $h'(s)=h^*(s)$, contradicting $s\in D$.

Both cases are impossible, so $D=\emptyset$ and $h'=h^*$.
\end{proof}

\noindent \textbf{Synchronous case.} By Lemma~\ref{lem:mono} the sequence $h^k$ is non-decreasing and bounded above by $h^*$ at every state, so it converges pointwise to some $h^\infty \le h^*$. The operators $\min$, $\max$, and finite averaging are continuous, so $\mathcal{T}_{MAME}$ is continuous and $h^\infty = \lim_k \mathcal{T}_{MAME}h^k = \mathcal{T}_{MAME}h^\infty$. Thus $h^\infty$ is a fixed point with $h^\infty\le h^*$, and Lemma~\ref{lem:fix} identifies it as $h^*$.

\noindent \textbf{Asynchronous case.} Suppose each round updates an arbitrary non-empty subset of states and every state is updated infinitely often. Lemmas~\ref{lem:adm} and~\ref{lem:mono} are pointwise statements, so they still apply to each updated state, and the iterates remain non-decreasing and bounded by $h^*$; hence they converge to some $h^\infty\le h^*$. Fix a state $s$. It is updated at infinitely many rounds $k_1<k_2<\cdots$, and at each such round $h^{k_t+1}(s)=\mathcal{T}_{MAME}h^{k_t}(s)$. Letting $t\to\infty$ and using continuity of $\mathcal{T}_{MAME}$ together with $h^{k}\to h^\infty$ gives $h^\infty(s)=\mathcal{T}_{MAME}h^\infty(s)$. Since $s$ was arbitrary, $h^\infty$ is a fixed point with $h^\infty\le h^*$, and Lemma~\ref{lem:fix} gives $h^\infty=h^*$. \hfill$\square$

\section{Proof of Theorem~\ref{thm:MAMEU}} \label{app:proof_thm3}
\begin{proof}
We first verify that the three successor classes are exhaustive and that $k\geq1$, then compute $\mathbb{E}[h_{AVG}(s)]$, and finally use the pointwise inequality $h_M(s)\geq h_{AVG}(s)$.

\emph{The classes are forced.} Every edge costs $c_0$, so every path cost, and hence every finite $h^*$ value, is an integer multiple of $c_0$. Because $G$ is undirected, both edges $(s,s_i)$ and $(s_i,s)$ exist, and the triangle inequality applied in each direction gives $h^*(s)\leq c_0+h^*(s_i)$ and $h^*(s_i)\leq c_0+h^*(s)$, that is $|h^*(s_i)-h^*(s)|\leq c_0$. An integer multiple of $c_0$ within $c_0$ of $h^*(s)$ equals $h^*(s)-c_0$, $h^*(s)$, or $h^*(s)+c_0$, so the three classes cover all $m$ successors. For $k\geq1$, note that $s$ is not the goal and $h^*(s)$ is finite, so a shortest path from $s$ to the goal exists; its first state $s_i$ satisfies $h^*(s_i)=h^*(s)-c_0$ and is a successor of $s$.

\emph{The expectation.} Because the graph is undirected with uniform edge cost $c_0$, every reverse cost in Eq.~\ref{eq:AVG} satisfies $c(s_i,s)=c_0$. Linearity of expectation applied to Eq.~\ref{eq:AVG}, followed by per-successor unbiasedness, gives
\begin{align*}
\mathbb{E}[h_{AVG}(s)]
&=
\frac{1}{m}
\sum_{i=1}^{m}
\bigl(
\mathbb{E}[h_{\theta^-}(s_i)]-c_0
\bigr)
\\
&=
\frac{1}{m}
\sum_{i=1}^{m}
\bigl(
h^*(s_i)-c_0
\bigr).
\end{align*}
The successor partition evaluates the sum of true costs as
\begin{align}
\sum_{i=1}^{m}h^*(s_i)
&=
k\bigl(h^*(s)-c_0\bigr)
+j\, h^*(s)
\notag\\
&\qquad
+(m-k-j)\bigl(h^*(s)+c_0\bigr)
\label{eq:app:classes}\\
&=
m h^*(s)+(m-2k-j)c_0,
\label{eq:app:collect}
\end{align}
where Eq.~\ref{eq:app:classes} groups the successors by class and Eq.~\ref{eq:app:collect} collects the $m$ copies of $h^*(s)$ and sums the coefficients of $c_0$, namely $-k+0+(m-k-j)=m-2k-j$. Substituting this equality into the preceding expectation yields
\[
\begin{aligned}
\mathbb{E}[h_{AVG}(s)]
&=
\frac{m h^*(s)+(m-2k-j)c_0}{m}-c_0 \\
&=
h^*(s)+\frac{m-2k-j}{m}c_0-\frac{m}{m}c_0 \\
&=
h^*(s)-\frac{2k+j}{m}c_0.
\end{aligned}
\]
Finally, Eq.~\ref{eq:MAME} defines $h_M(s)$ as the maximum of $h_B(s)$ and $h_{AVG}(s)$. Therefore $h_M(s)\geq h_{AVG}(s)$ for every realization. Taking expectations preserves the inequality and gives
\[
\mathbb{E}[h_M(s)]
\geq
\mathbb{E}[h_{AVG}(s)]
=
h^*(s)-\frac{2k+j}{m}c_0.
\]
The derivation uses only the successor partition and the mean of each error. It does not use error variances or independence among successor errors.
\end{proof}

\begin{proof}[Proof of Corollary~\ref{cor:mame_universal}]
Theorem~\ref{thm:MAMEU} gives $h^*(s)-\mathbb{E}[h_M(s)]\leq\frac{2k+j}{m}c_0$. The class sizes satisfy $k\geq1$, $j\geq0$, and $k+j\leq m$, so $2k+j\leq 2k+2j\leq 2m$ and therefore $\frac{2k+j}{m}\leq2$. The bound $2c_0$ is attained in the limiting topology $k=m$, in which every successor lies one step closer to the goal.
\end{proof}

\section{Experimental Setup and Hyperparameters} \label{app:hyperparams}
Our implementation extends the public DeepCubeA codebase~\citep{deepcubeagithub} with the DoBell and MAME target-update operators, exposing the update rule as a \texttt{train\_method} option selected by the values \texttt{bellman}, \texttt{double} (DoBell), and \texttt{average} (MAME). The submitted code archive contains the training, search, and underestimation-measurement code, together with the exact commands that reproduce every reported configuration; the plotting scripts that render the figures and tables from those outputs are not included.

\paragraph{Hyperparameter selection.} We performed no hyperparameter search. Every training hyperparameter in Table~\ref{tab:hp_values} is inherited unchanged from DeepCubeA for the corresponding domain, and all three operators share the same values, the same network architecture, and identical sequences of sampled training states. This is deliberate: the backup operator is then the only variable that differs between conditions, so any measured difference is attributable to it. The only parameters we vary are the search-time batch size $B$ and weight $\lambda$, swept over the ranges reported in Section~\ref{app:heatmaps}; Table~\ref{tab:hp_values_search} lists the default operating point used in the main text.

\paragraph{Infrastructure and determinism.} Each configuration is trained with three seeds ($5,10,15$) on an Nvidia RTX 3090 GPU with 60GB of RAM; training takes approximately five days per seed and domain. The software environment is Python 3.9.18, PyTorch 2.0.1 with CUDA 11.7 and cuDNN 8.5.0, NumPy 1.25.2, and SciPy 1.13.1, pinned in the Conda environment file shipped with the code. Runs are made deterministic rather than merely seeded: a single per-run seed initializes the Python \texttt{random}, NumPy, and PyTorch CPU and CUDA generators, and we additionally set \texttt{torch.use\_deterministic\_algorithms(True)} and \texttt{cudnn.deterministic}, disable \texttt{cudnn.benchmark}, and export \texttt{CUBLAS\_WORKSPACE\_CONFIG=:16:8} so that cuBLAS reductions are reproducible. Generator states are checkpointed alongside the network so that an interrupted run resumes on the same random stream.

\smallskip \noindent \textbf{Domains.} The Sliding Tile Puzzle uses an $N$-tile square grid with one blank ($4\times4$ for $N=15$, $6\times6$ for $N=35$) and the four blank moves, with an inapplicable move realized as a unit-cost self-loop so that $m=4$ uniformly. The Rubik's Cube uses the quarter-turn metric, giving $m=12$. Lights Out uses a $7\times7$ toggle grid in which each of the $m=49$ presses flips a cell and its orthogonal neighbors. All edge costs are $1$ in every domain, and every action is its own inverse or has its inverse in the action set, so all four state spaces are undirected as MAME requires. Two consequences for the implementation are worth recording: because all costs are equal, the selection step of Eq.~\ref{eq:double_bell_1} may drop the constant $c(s,s')$ without changing the $\argmin$, and the reverse-cost adjustment of Eq.~\ref{eq:AVG} reduces to subtracting the constant $2c_0=2$ from the mean of $c(s,s')+h_{\theta^-}(s')$. The code implements these unit-cost specializations; the general forms in Eqs.~\ref{eq:double_bell_1} and~\ref{eq:AVG} are what a non-uniform-cost domain requires.

Tables~\ref{tab:hp_values} and~\ref{tab:hp_values_search} list the training and search (BWAS) hyperparameters.

\begin{table*}[ht]
    \centering
    \caption{Training hyperparameter values.}
    \label{tab:hp_values}
    \begin{tabular}{lcccc}
    \toprule
    Parameter & Rubik's Cube & 15-Tile & 35-Tile & Lights Out \\
    \midrule
    states\_per\_update & 5e7 & 5e7 & 5e7 & 5e5 \\
    batch\_size & 10000 & 10000 & 10000 & 1000 \\
    loss\_thresh & 0.06 & 0.1 & 1.0 & 1.0 \\
    back\_max & 30 & 500 & 1000 & 50 \\
    max\_update\_steps & 1 & 1 & 200 & 200 \\
    update\_method & GBFS & GBFS & GBFS & ASTAR \\
    max\_itrs & 1e6 & 1e6 & 1e6 & 1e6 \\
    num\_update\_procs & 5 & 5 & 5 & 5 \\
    lr & 0.001 & 0.001 & 0.001 & 0.001 \\
    lr\_d & 0.9999993 & 0.9999993 & 0.9999993 & 0.9999993 \\
    \bottomrule
    \end{tabular}
\end{table*}

\begin{table*}[ht]
    \centering
    \caption{BWAS search hyperparameter values. These are the default operating points reported in the main text; Section~\ref{app:heatmaps} sweeps \texttt{batch\_size} and \texttt{weight}.}
    \label{tab:hp_values_search}
    \begin{tabular}{lcccc}
    \toprule
    Parameter & Rubik's Cube & 15-Tile & 35-Tile & Lights Out \\
    \midrule
    batch\_size & 10000 & 20000 & 20000 & 1000 \\
    weight ($\lambda$) & 0.6 & 0.8 & 0.8 & 0.2 \\
    nnet\_batch\_size & 10000 & 10000 & 10000 & 10000 \\
    solution\_time\_cap (min) & 10 & 10 & 10 & 10 \\
    \bottomrule
    \end{tabular}
\end{table*}

\section{Solution Quality and Per-Instance Effort} \label{app:quality}
\begin{figure*}[tb]
    \centering
    \begin{subfigure}{0.24\textwidth}
        \includegraphics[width=\linewidth]{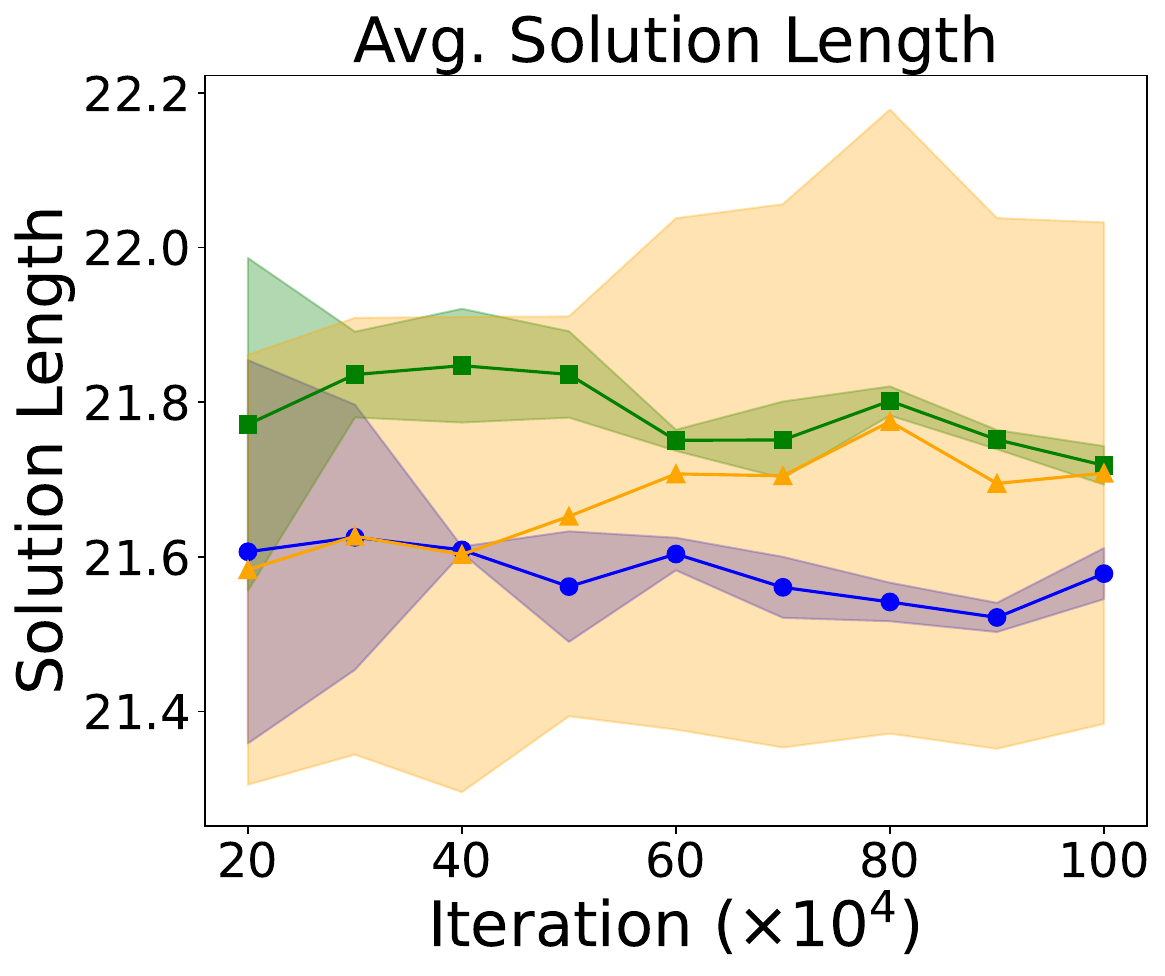}
        \caption{Rubik's Cube}
    \end{subfigure}
    \hfill
    \begin{subfigure}{0.24\textwidth}
        \includegraphics[width=\linewidth]{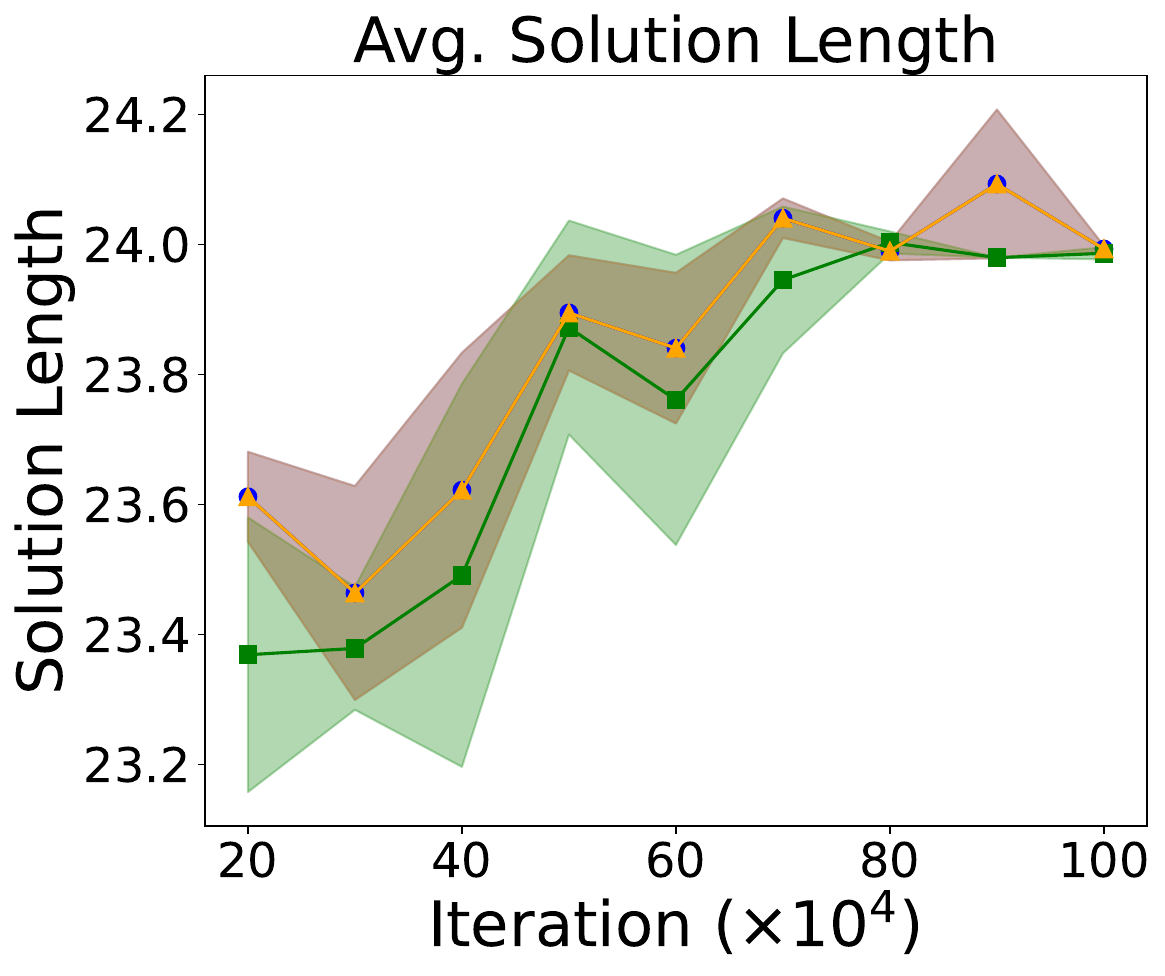}
        \caption{Lights Out}
    \end{subfigure}
    \hfill
    \begin{subfigure}{0.24\textwidth}
        \includegraphics[width=\linewidth]{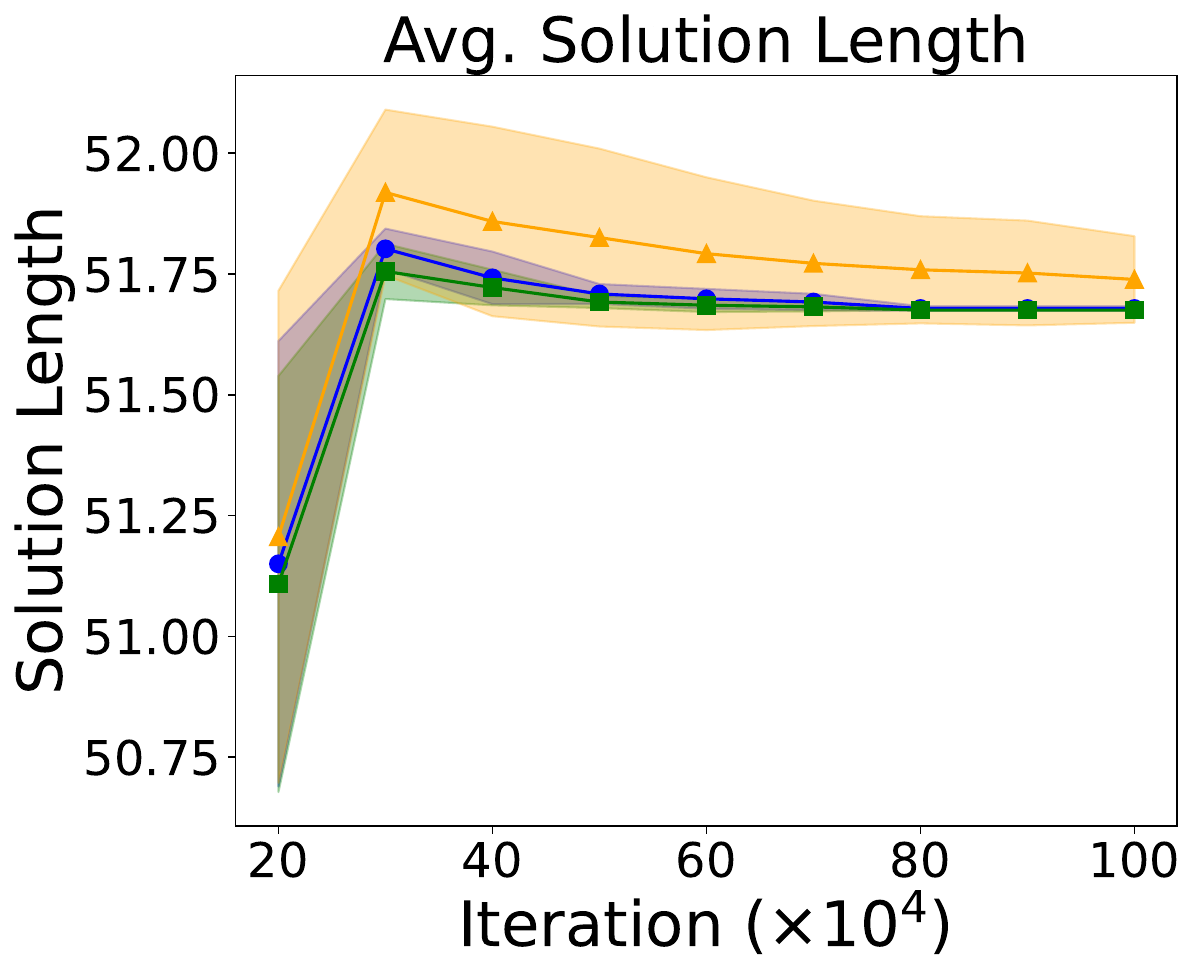}
        \caption{15-Tile}
    \end{subfigure}
    \hfill
    \begin{subfigure}{0.24\textwidth}
        \includegraphics[width=\linewidth]{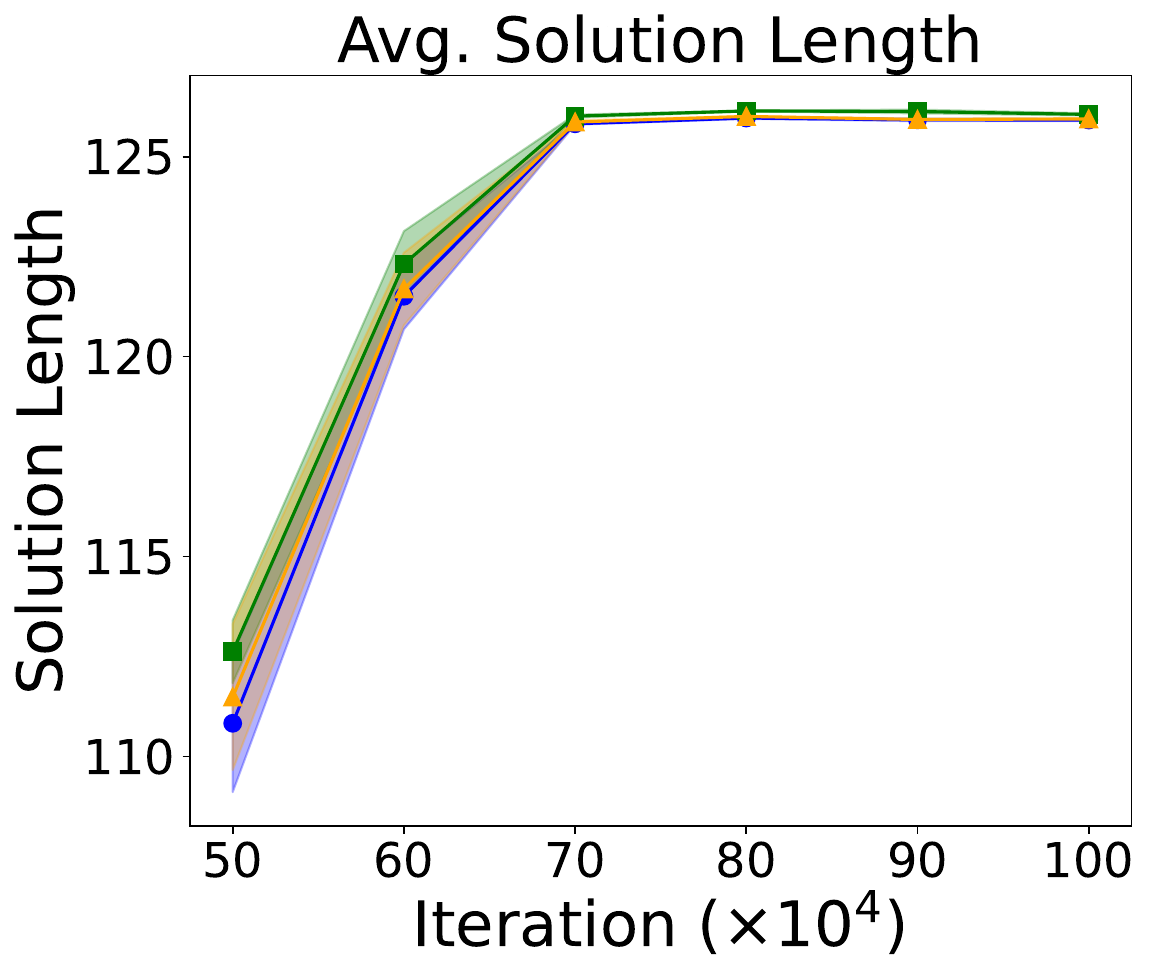}
        \caption{35-Tile}
    \end{subfigure}
    \caption{Average solution length over training (instances solved by all methods).}
    \label{fig:sollen}
\end{figure*}

\begin{figure*}[tb]
    \centering
    \begin{subfigure}{0.24\textwidth}
        \includegraphics[width=\linewidth]{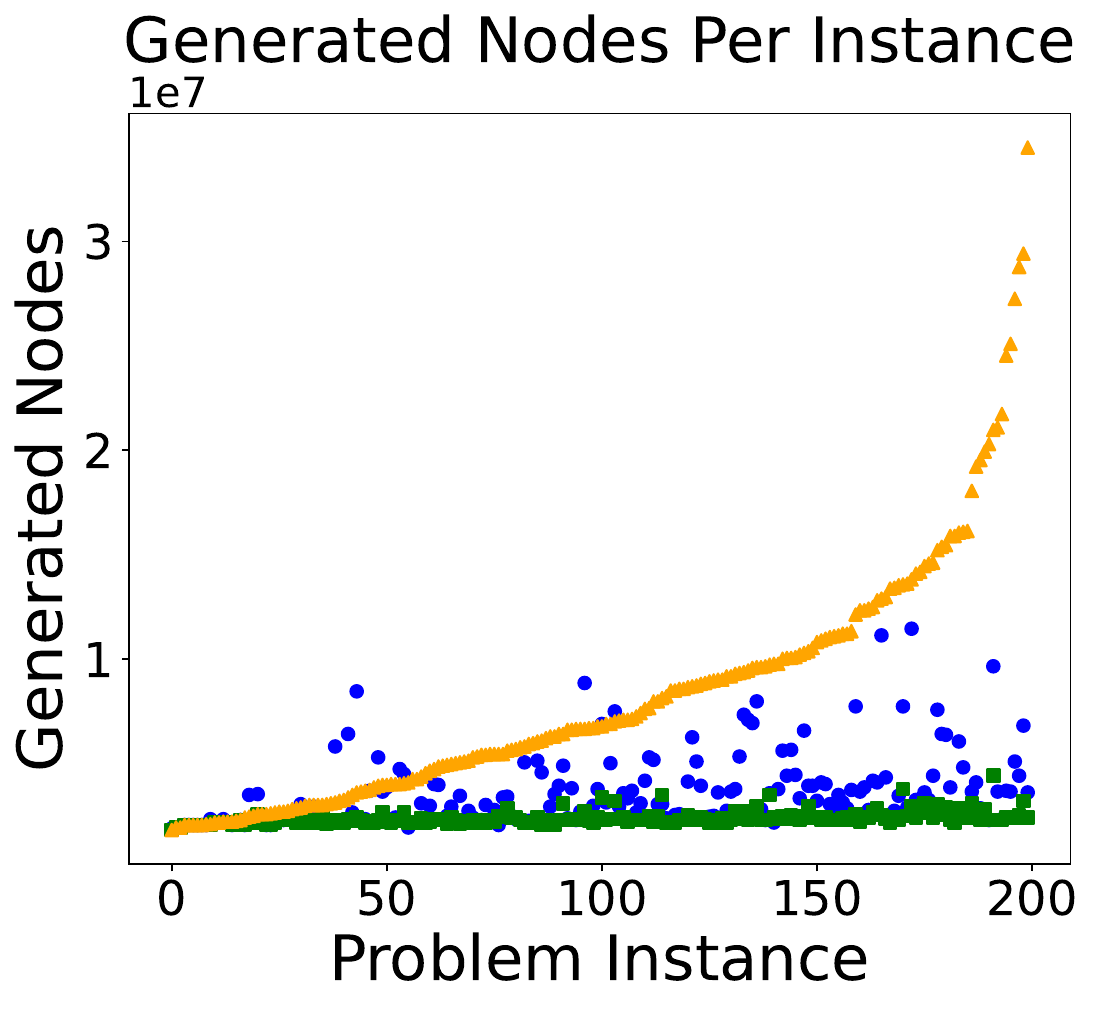}
        \caption{Rubik's Cube}
    \end{subfigure}
    \hfill
    \begin{subfigure}{0.24\textwidth}
        \includegraphics[width=\linewidth]{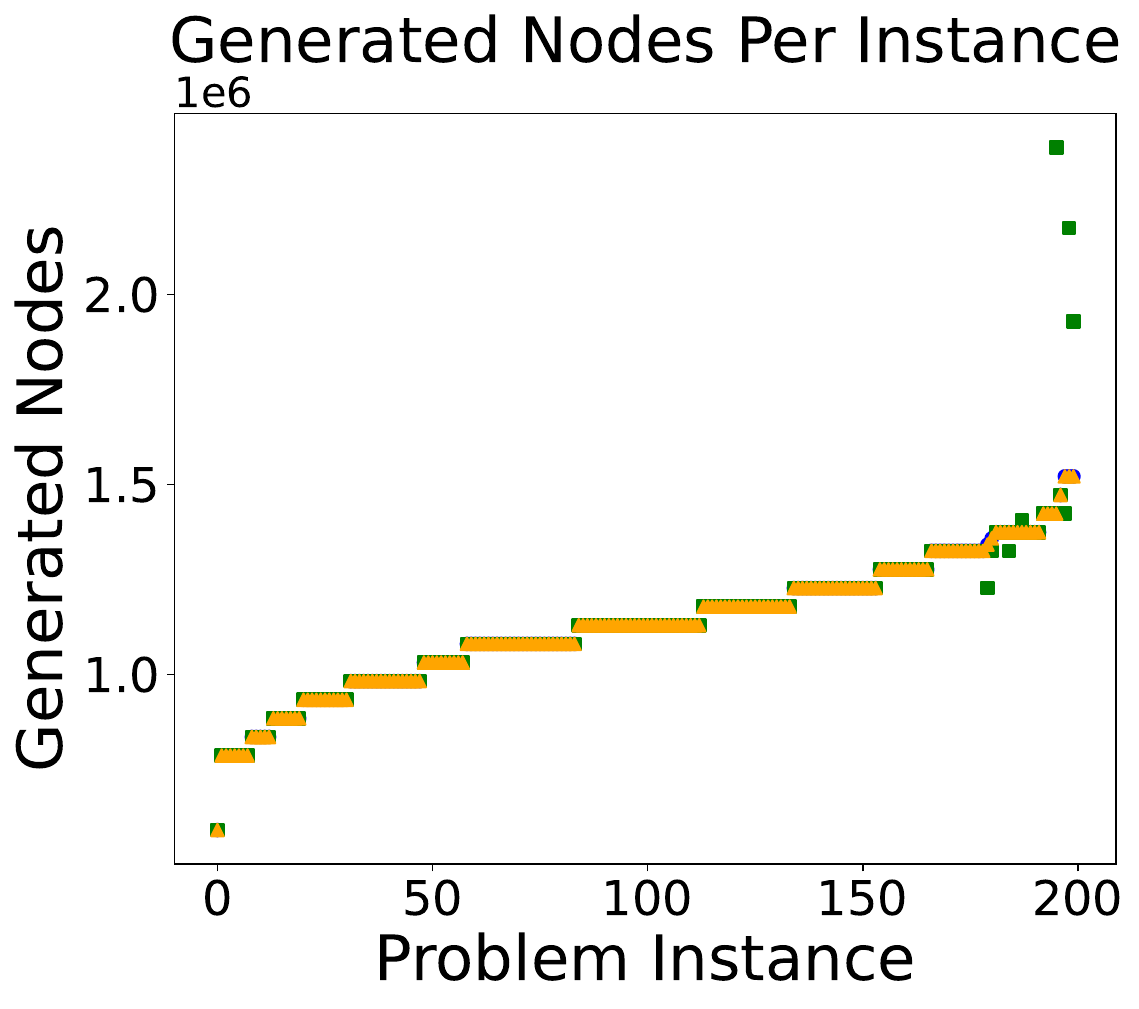}
        \caption{Lights Out}
    \end{subfigure}
    \hfill
    \begin{subfigure}{0.24\textwidth}
        \includegraphics[width=\linewidth]{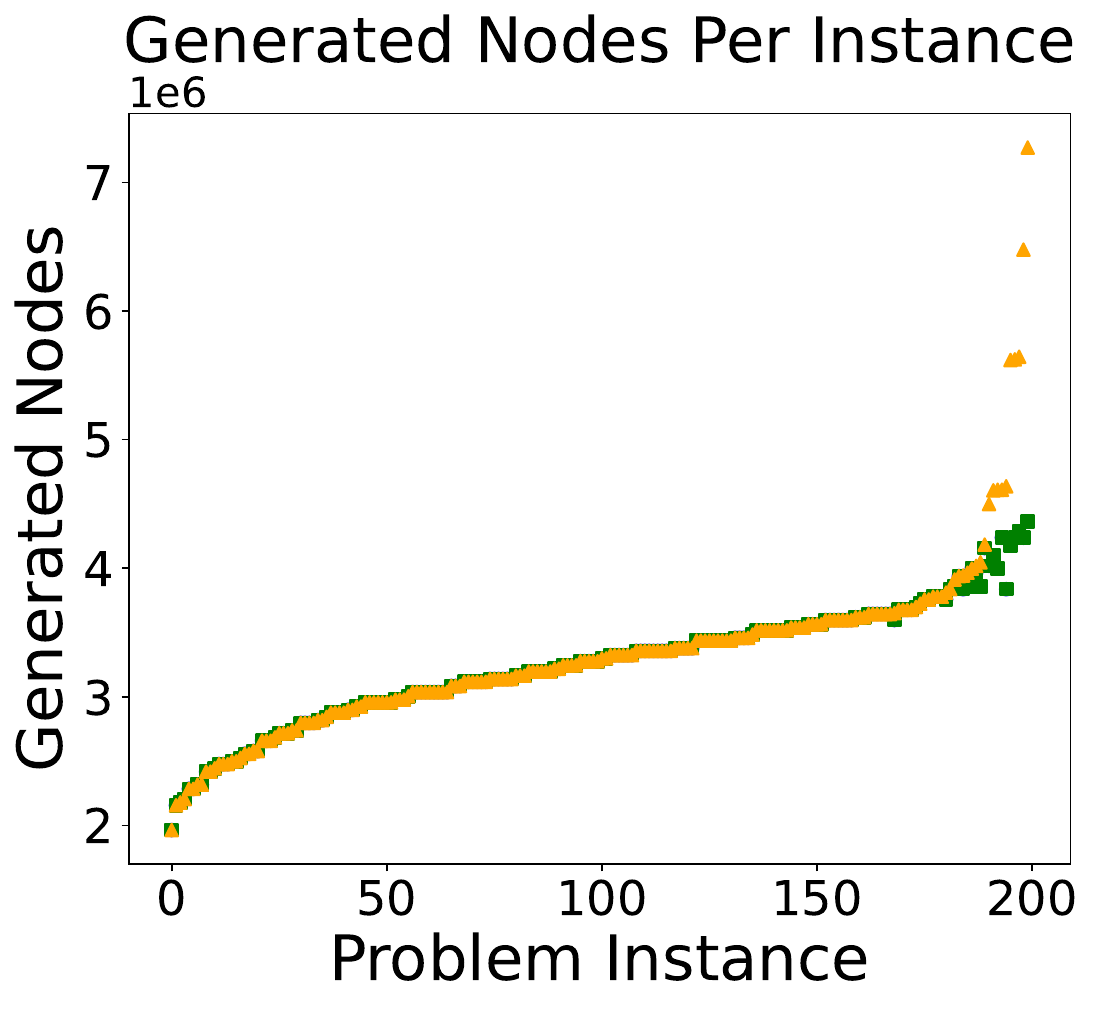}
        \caption{15-Tile}
    \end{subfigure}
    \hfill
    \begin{subfigure}{0.24\textwidth}
        \includegraphics[width=\linewidth]{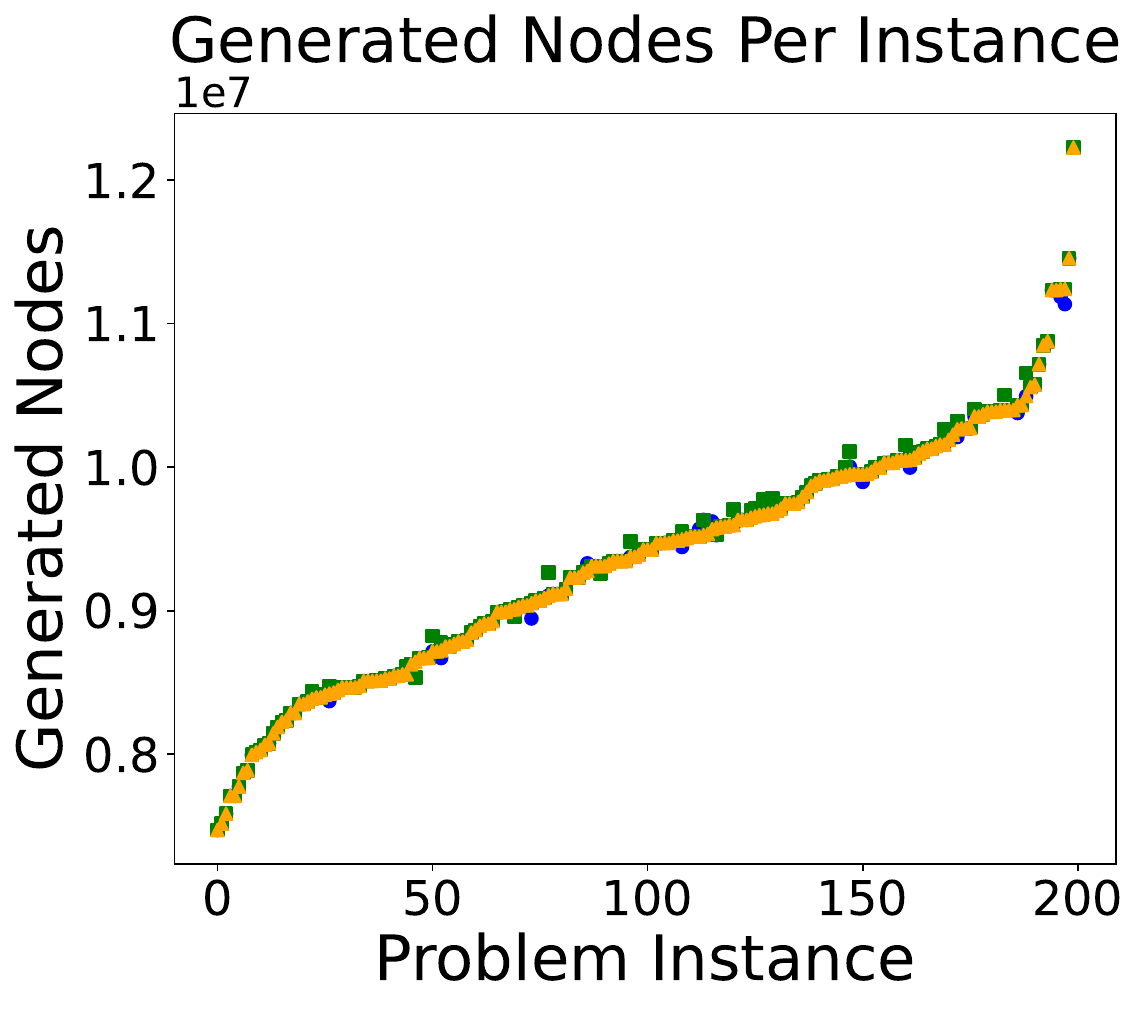}
        \caption{35-Tile}
    \end{subfigure}
    \caption{Per-instance generated nodes for fully-trained models, sorted by the Bellman baseline (log scale).}
    \label{fig:scatter}
\end{figure*}

Figure~\ref{fig:sollen} tracks average solution length over training, and
Figure~\ref{fig:scatter} reports per-instance generated nodes for the
fully-trained models, sorted by the Bellman baseline. Two points support the
main-text claims. First, solution length is essentially unchanged across
operators on every benchmark, so the node reductions in
Figure~\ref{fig:res:nodes} are pruning gains rather than a quality trade.
Second, the per-instance view shows where the gains come from: the
distributions coincide on easy instances and separate by orders of magnitude on
the hardest ones, which is the behavior expected if underestimation is what
drives the search into large low-$f$ regions.

\section{Search-Configuration Sweep} \label{app:heatmaps}
\begin{figure*}[p]
    \centering
    \begin{subfigure}{0.7\textwidth}
        \includegraphics[width=\linewidth]{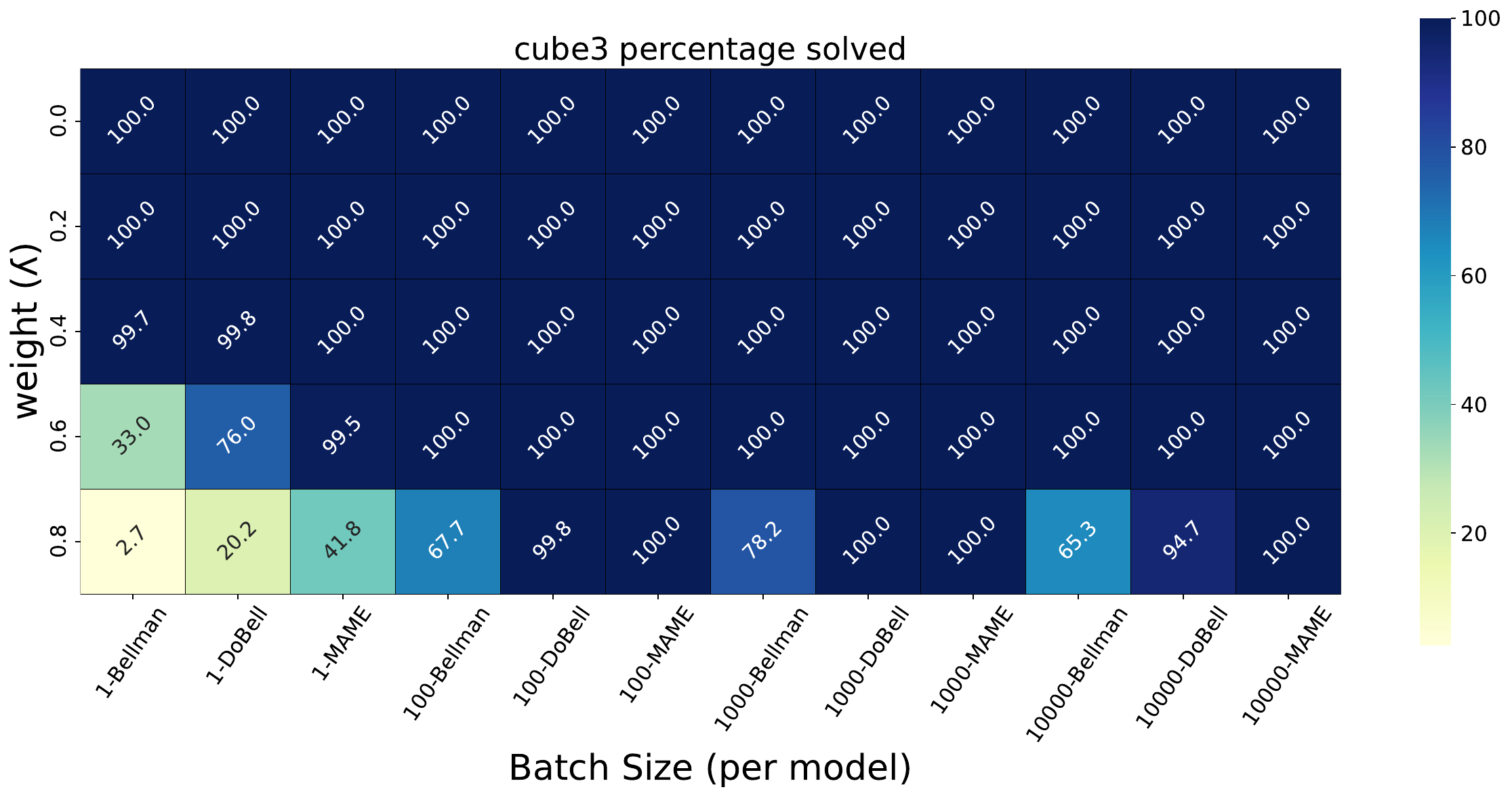}
    \end{subfigure}
    \begin{subfigure}{0.7\textwidth}
        \includegraphics[width=\linewidth]{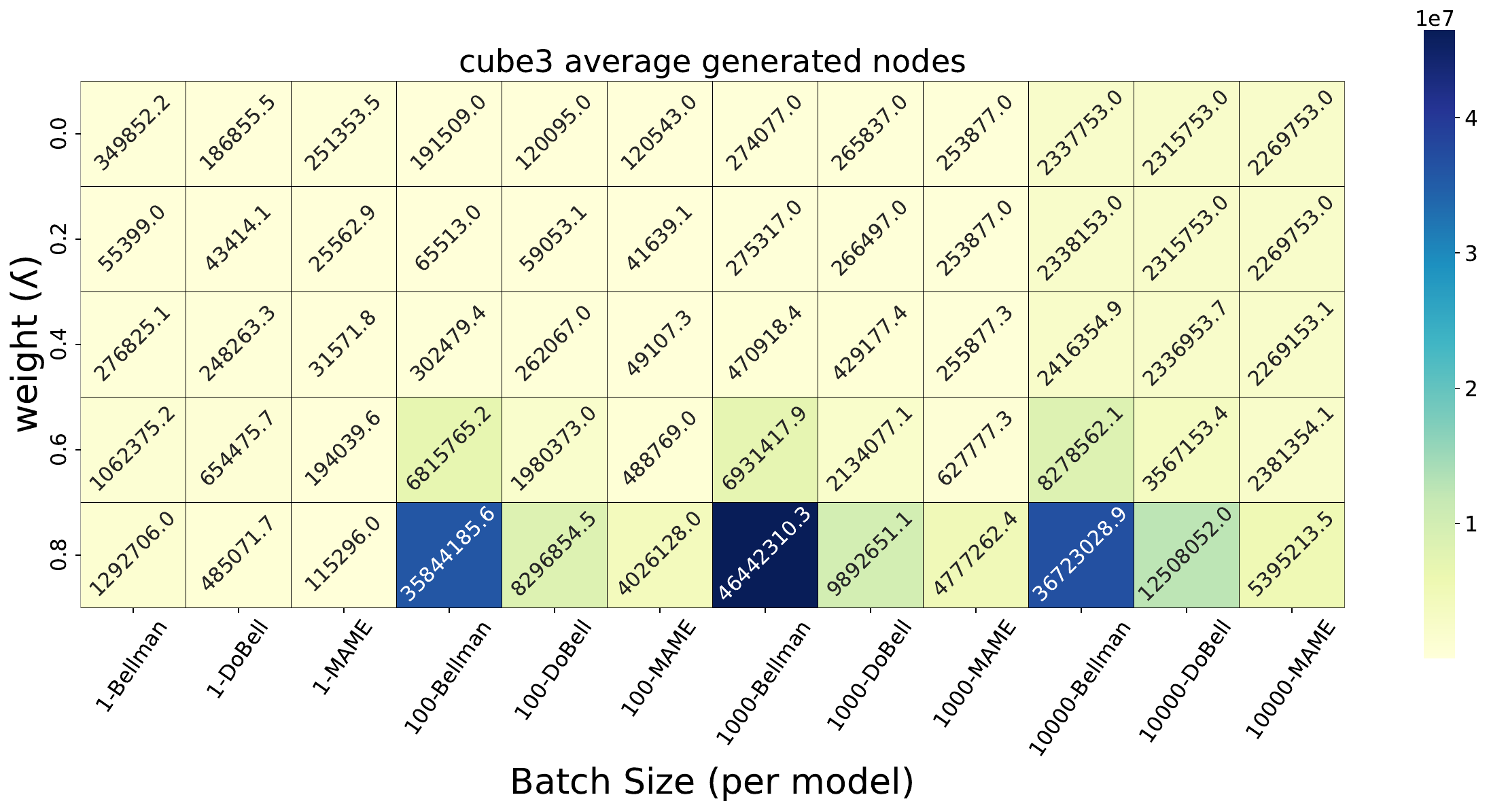}
    \end{subfigure}
    \begin{subfigure}{0.7\textwidth}
        \includegraphics[width=\linewidth]{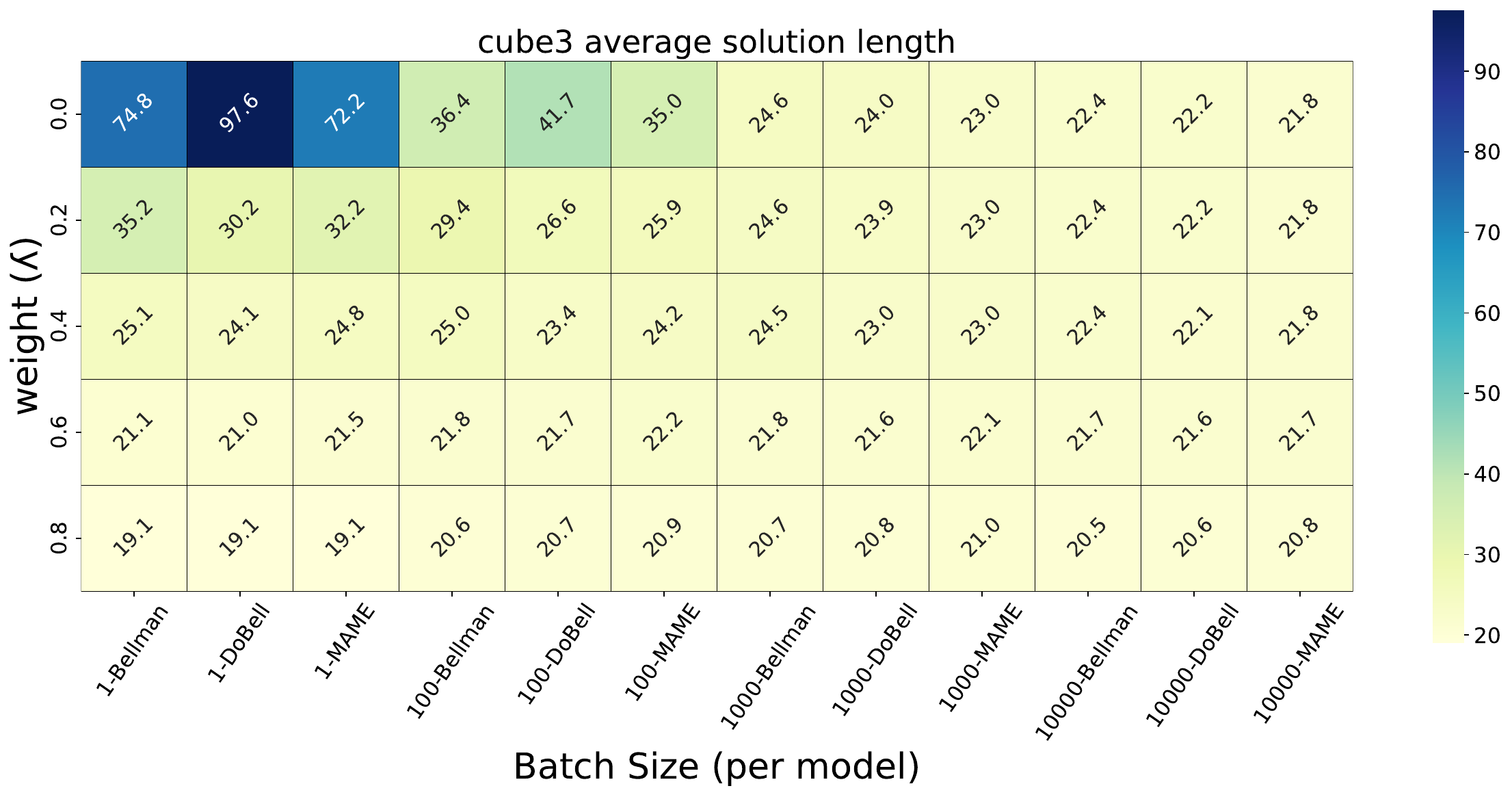}
    \end{subfigure}
    \caption{Rubik's Cube: percentage solved (top), average generated nodes (middle), and average solution length (bottom) for each search batch size $B$ and suboptimality weight $\lambda$. Columns are labeled $B$-operator.}
    \label{fig:heat:cube}
\end{figure*}

\begin{figure*}[p]
    \centering
    \begin{subfigure}{0.65\textwidth}
        \includegraphics[width=\linewidth]{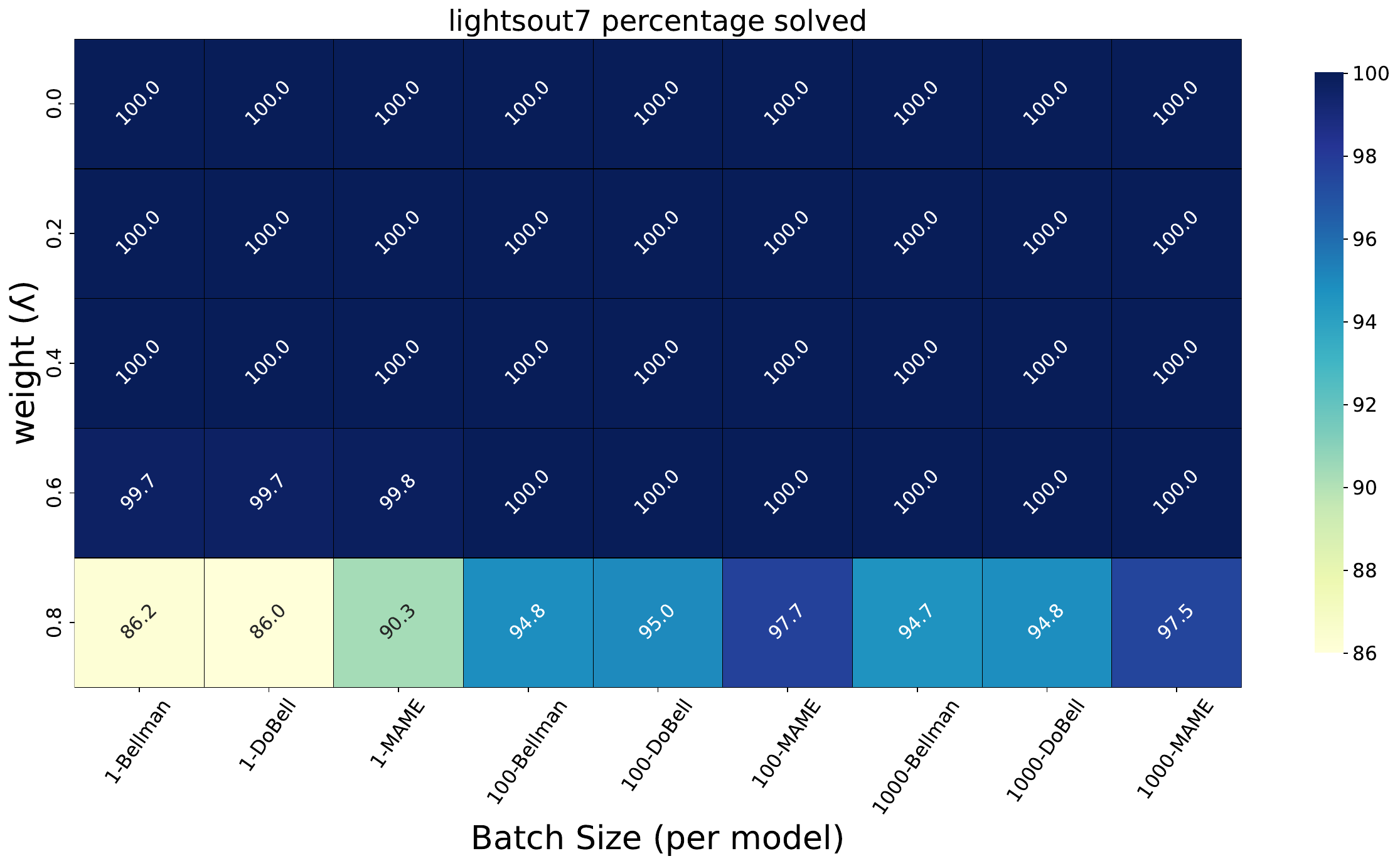}
    \end{subfigure}
    \begin{subfigure}{0.65\textwidth}
        \includegraphics[width=\linewidth]{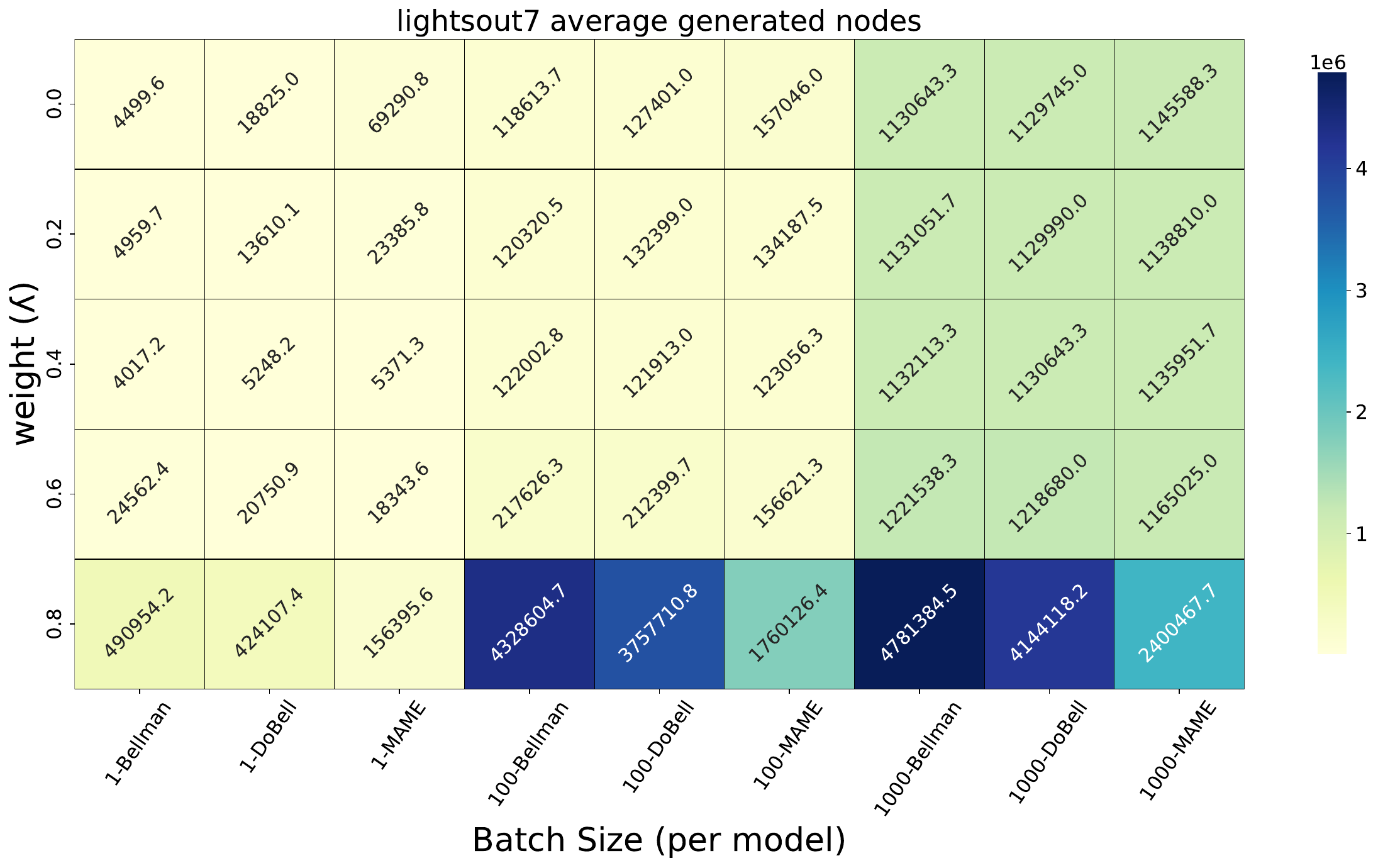}
    \end{subfigure}
    \begin{subfigure}{0.65\textwidth}
        \includegraphics[width=\linewidth]{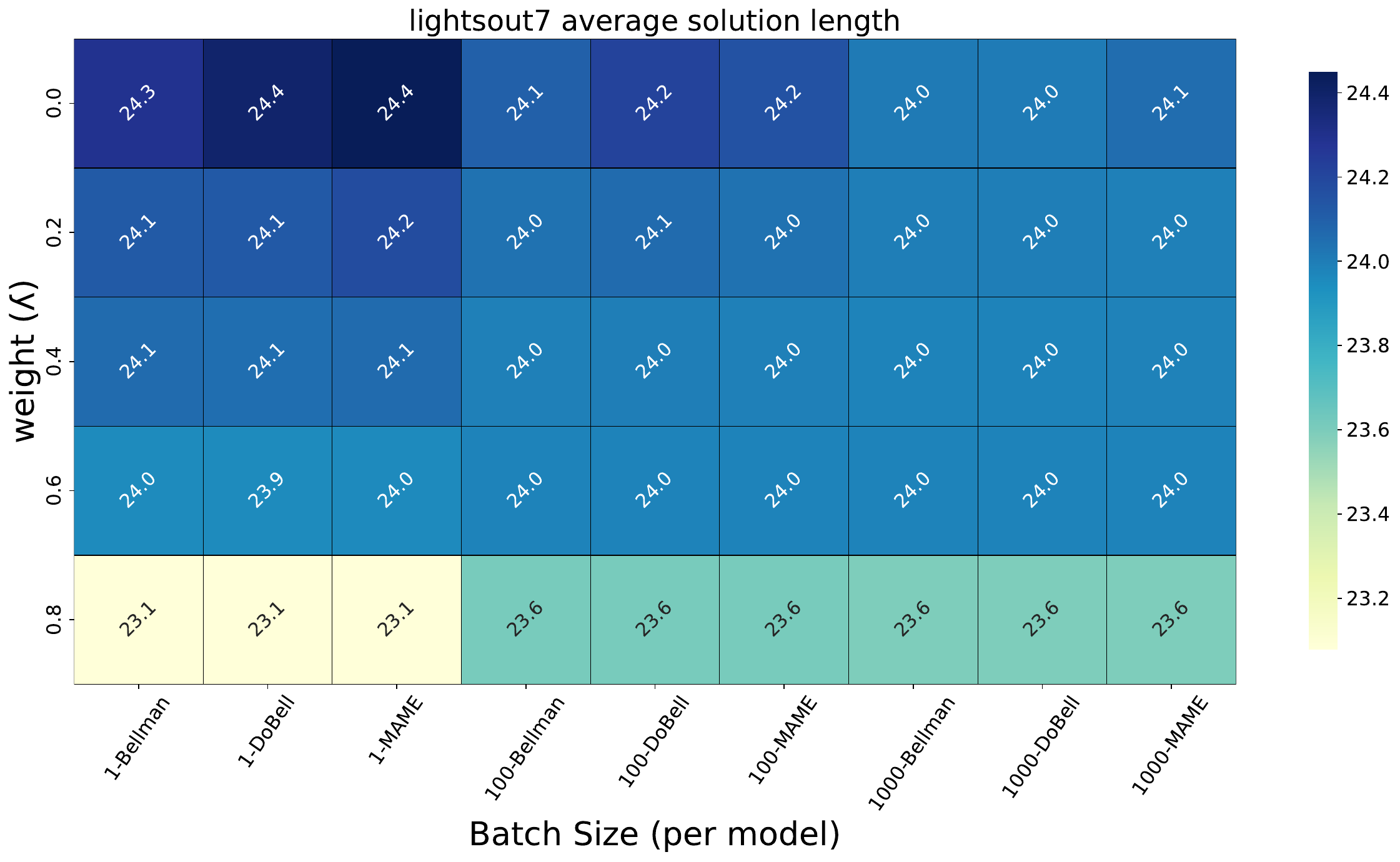}
    \end{subfigure}
    \caption{Lights Out ($7\times7$): percentage solved (top), average generated nodes (middle), and average solution length (bottom) across search configurations.}
    \label{fig:heat:lo7}
\end{figure*}

\begin{figure*}[p]
    \centering
    \begin{subfigure}{0.75\textwidth}
        \includegraphics[width=\linewidth]{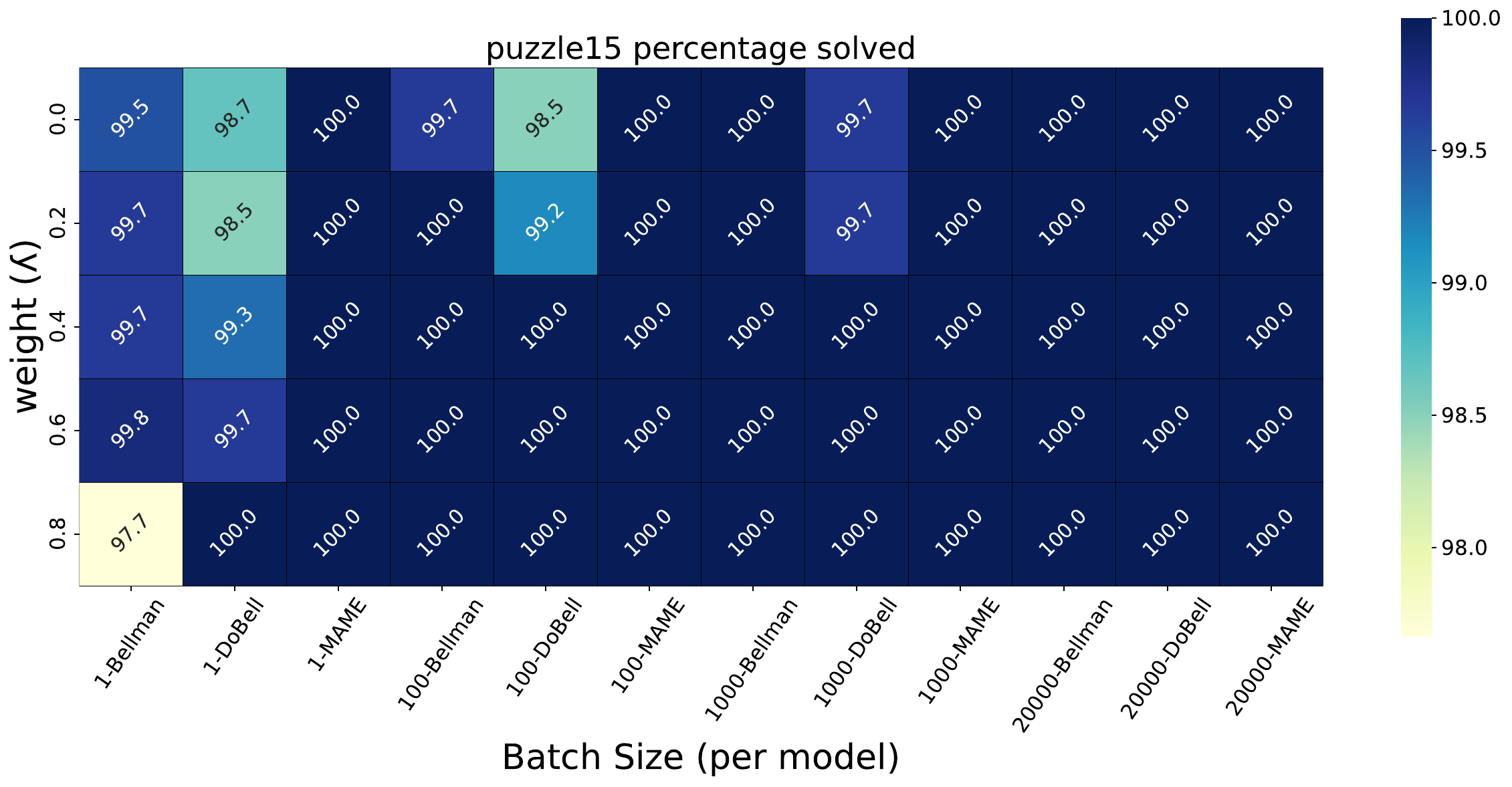}
    \end{subfigure}
    \begin{subfigure}{0.75\textwidth}
        \includegraphics[width=\linewidth]{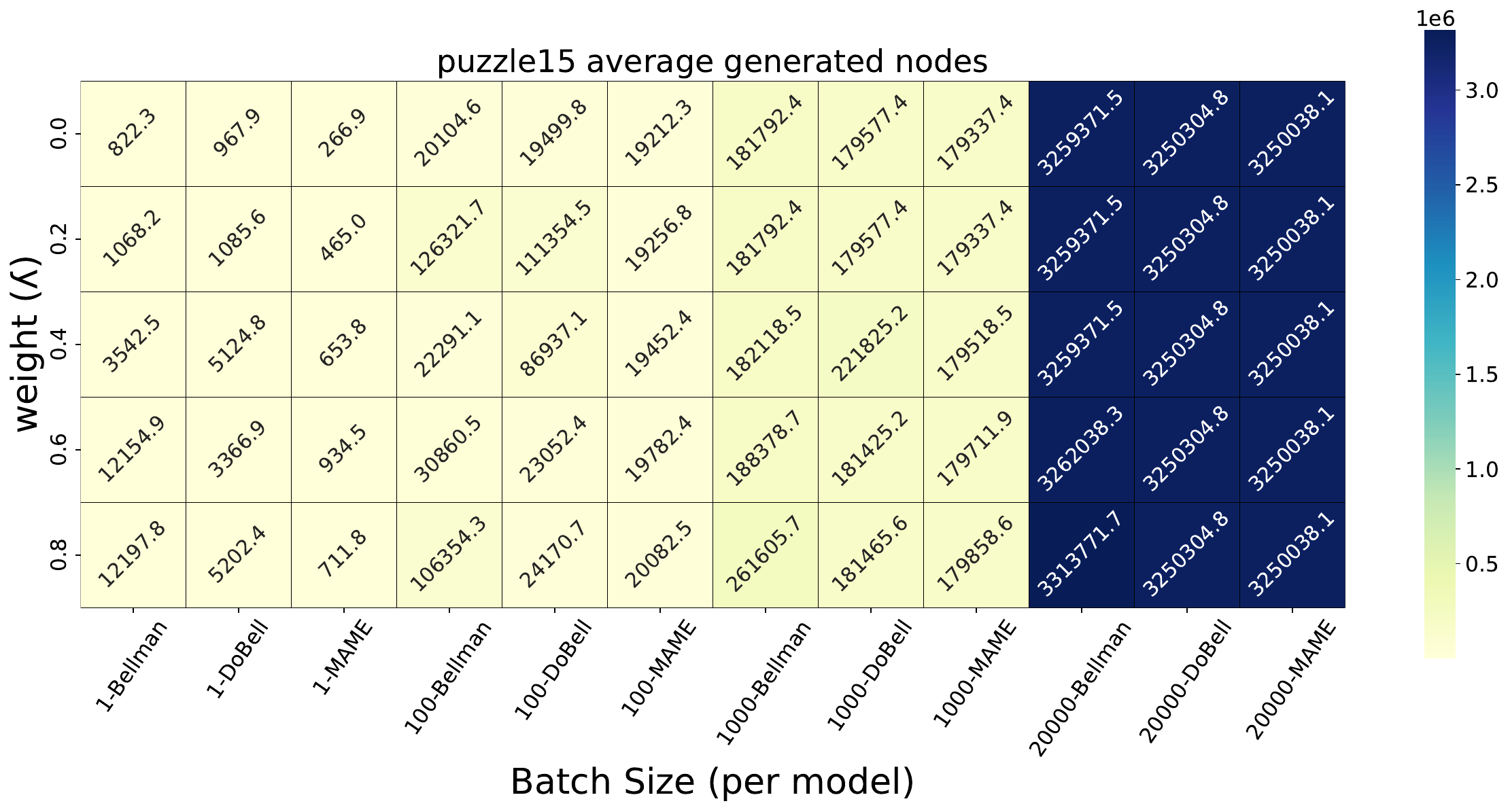}
    \end{subfigure}
    \begin{subfigure}{0.75\textwidth}
        \includegraphics[width=\linewidth]{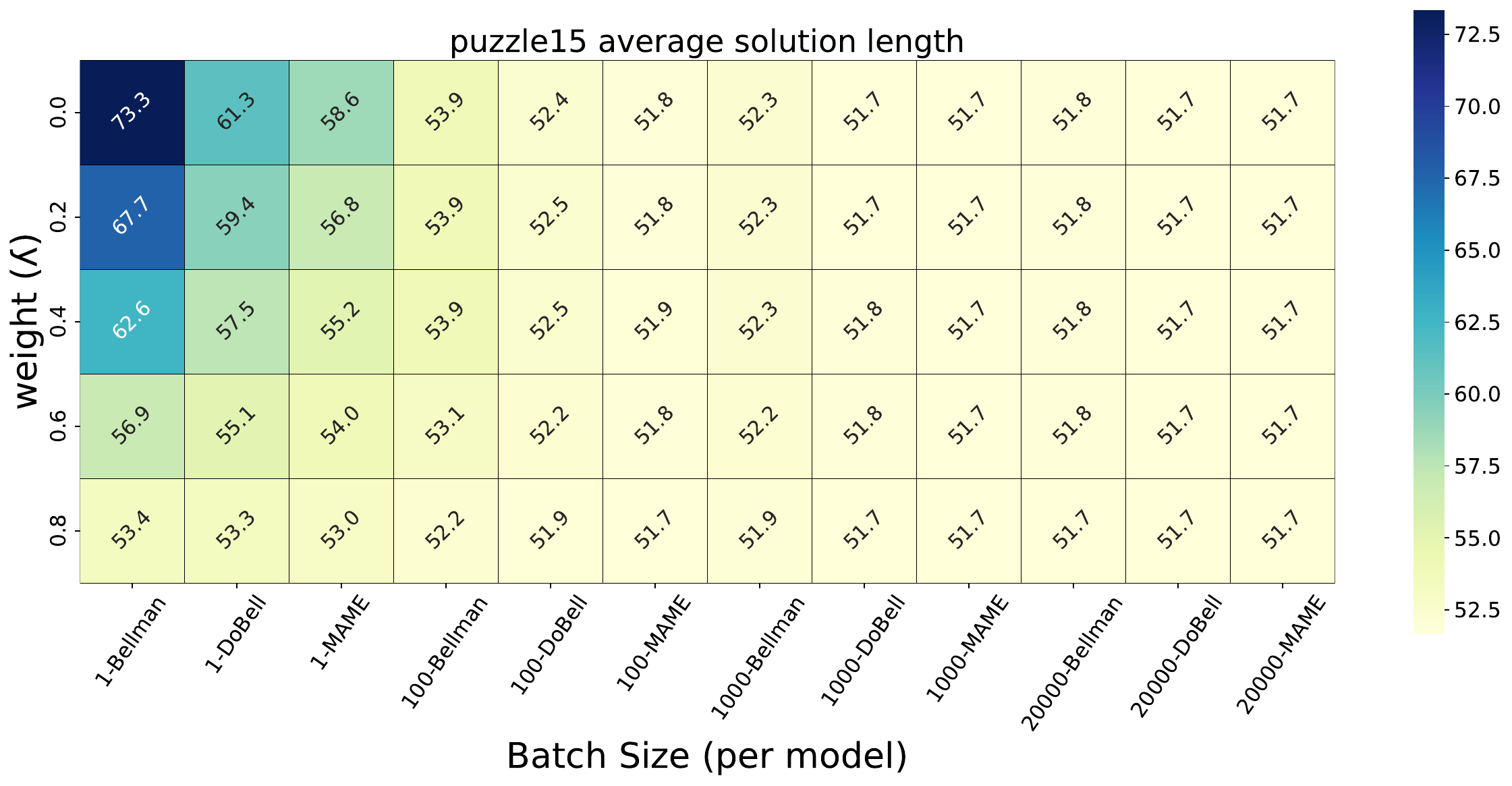}
    \end{subfigure}
    \caption{15-Tile: percentage solved (top), average generated nodes (middle), and average solution length (bottom) across search configurations.}
    \label{fig:heat:stp15}
\end{figure*}

\begin{figure*}[p]
    \centering
    \begin{subfigure}{0.75\textwidth}
        \includegraphics[width=\linewidth]{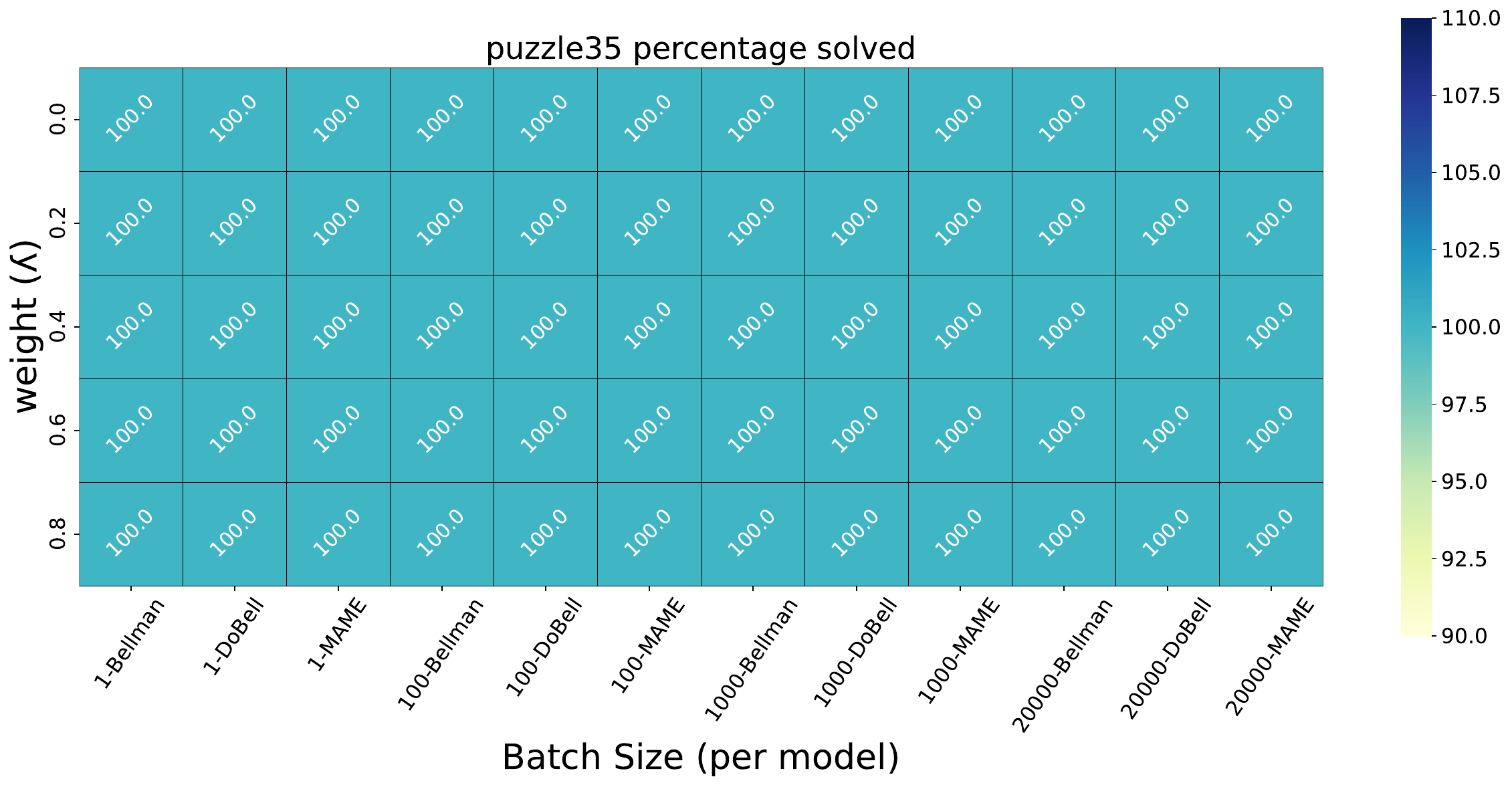}
    \end{subfigure}
    \begin{subfigure}{0.75\textwidth}
        \includegraphics[width=\linewidth]{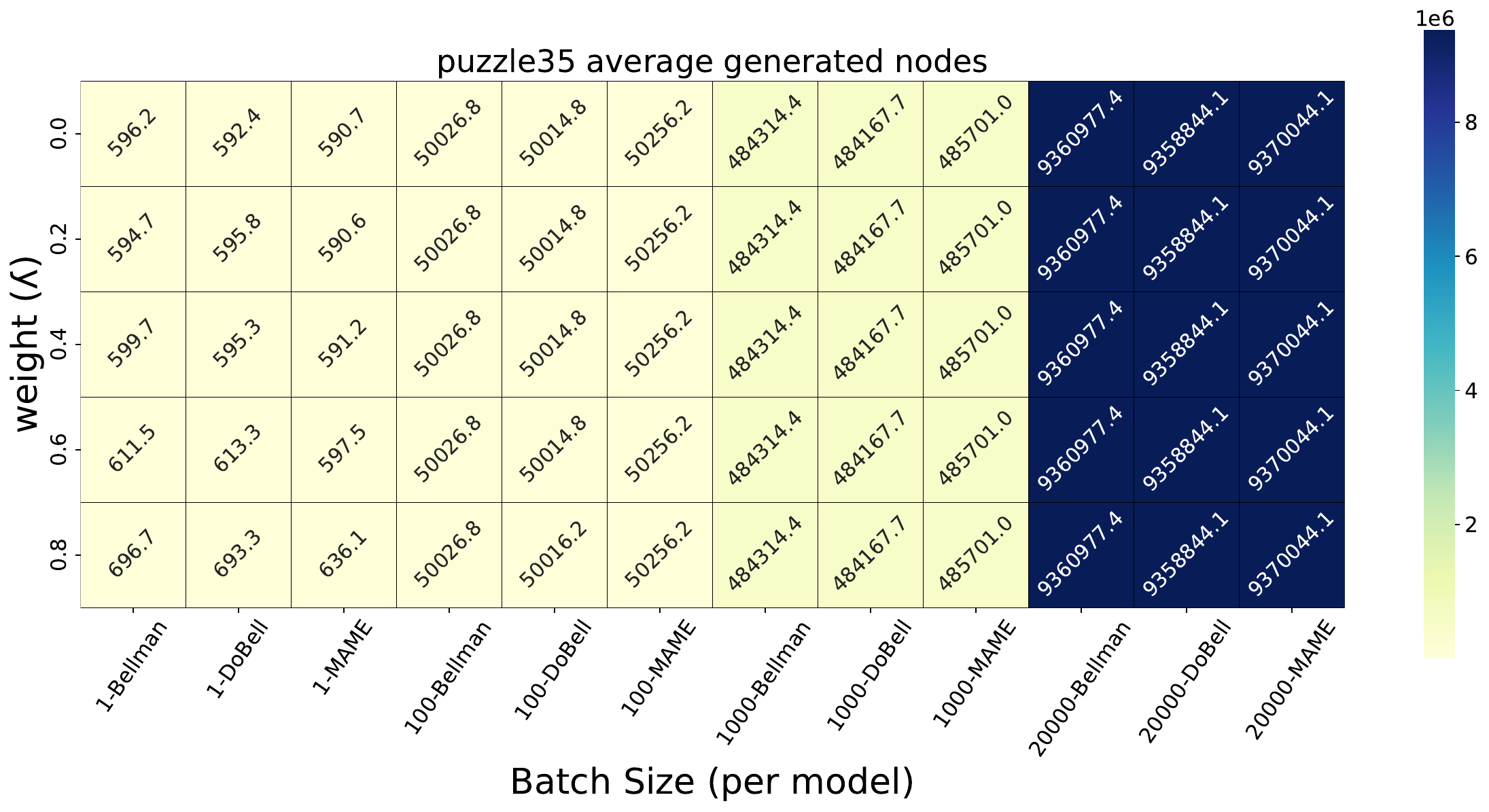}
    \end{subfigure}
    \begin{subfigure}{0.75\textwidth}
        \includegraphics[width=\linewidth]{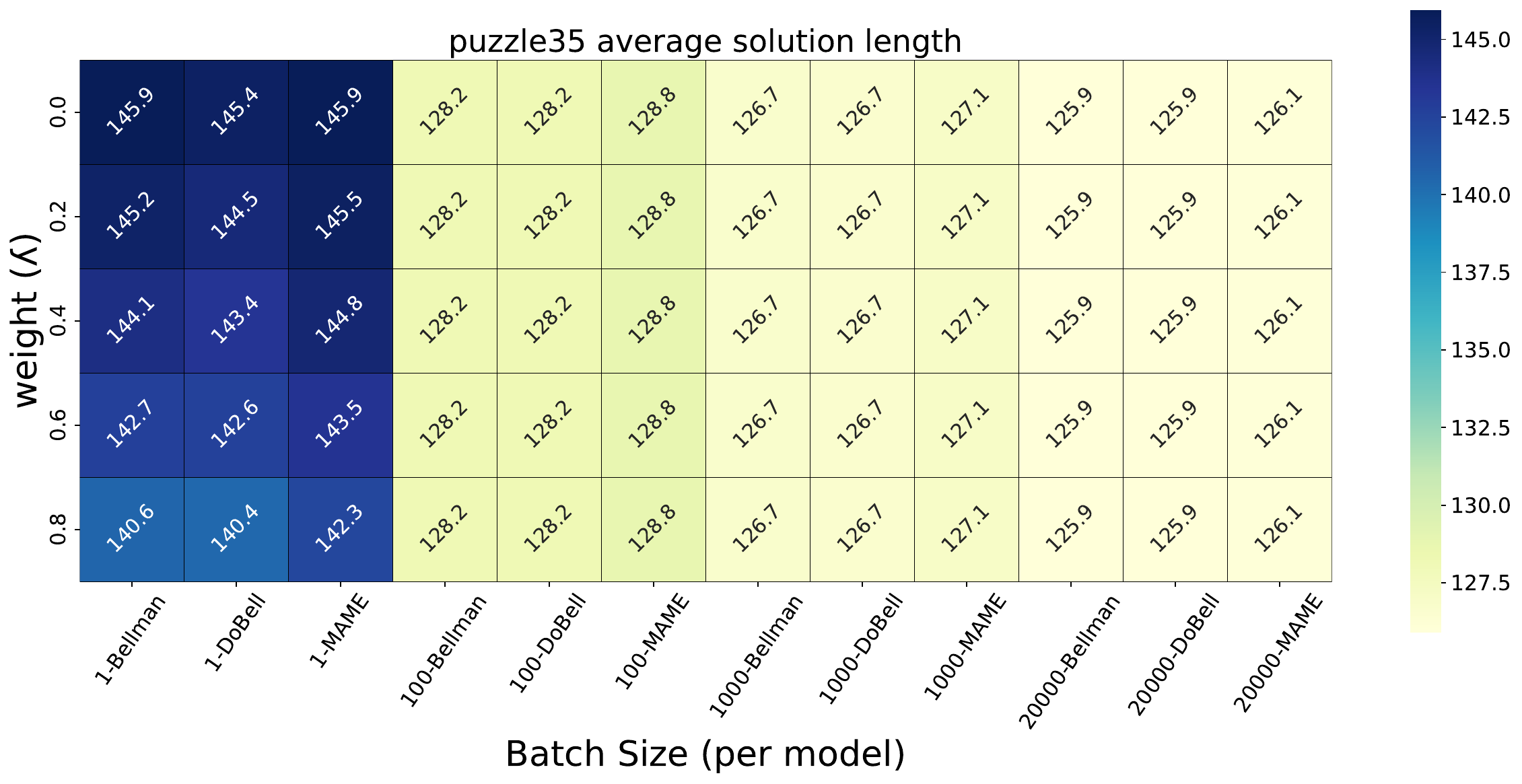}
    \end{subfigure}
    \caption{35-Tile: percentage solved (top), average generated nodes (middle), and average solution length (bottom) across search configurations.}
    \label{fig:heat:stp35}
\end{figure*}

To test whether the results depend on a single operating point, we re-ran every fully-trained checkpoint with BWAS across batch sizes $B$ and suboptimality weights $\lambda\in\{0.0,0.2,0.4,0.6,0.8\}$: $20$ configurations for the Cube and both STP sizes, and $15$ for Lights Out. Figures~\ref{fig:heat:cube}--\ref{fig:heat:stp35} report percentage solved, average generated nodes, and average solution length for each $(B,\lambda,\text{operator})$ cell. Across all four benchmarks, increasing $B$ or $\lambda$ raises node generations and lowers solution cost, as expected.

Table~\ref{tab:sweep-summary} classifies each configuration by the node-generation ratio against standard Bellman, counting a reduction or increase of more than $5\%$ as a win or a loss and anything inside that band as a tie. The band matters because at large $B$ the batch rather than the heuristic sets the node count, so raw win counts would credit differences of a fraction of a percent. The paragraphs below record where each operator loses as well as where it wins.

\begin{table}[ht]
    \centering
    \caption{Search-configuration sweep, classified by node generations against standard Bellman: win means a reduction above $5\%$, loss an increase above $5\%$, tie a difference within $\pm5\%$. \textbf{Best} is the largest observed reduction factor.}
    \label{tab:sweep-summary}
    \footnotesize
    \begin{tabular}{lccccc}
    \toprule
    & & \multicolumn{2}{c}{\textbf{DoBell}} & \multicolumn{2}{c}{\textbf{MAME}} \\
    \cmidrule(lr){3-4}\cmidrule(lr){5-6}
    \textbf{Benchmark} & \textbf{Cfgs} & \textbf{W/T/L} & \textbf{Best} & \textbf{W/T/L} & \textbf{Best} \\
    \midrule
    Rubik's Cube & 20 & 15/5/0  & $4.7\times$   & 18/2/0  & $13.9\times$ \\
    15-Tile      & 20 & 6/10/4  & $4.4\times$   & 10/10/0 & $17.1\times$ \\
    35-Tile      & 20 & 0/20/0  & $1.01\times$  & 1/19/0  & $1.10\times$ \\
    Lights Out   & 15 & 4/6/5   & $1.2\times$   & 5/5/5   & $3.1\times$ \\
    \bottomrule
    \end{tabular}
\end{table}

\smallskip \noindent \textbf{Rubik's Cube.} The ranking is uniform: both operators generate strictly fewer nodes and solve at least as many instances as Bellman in all $20$ configurations, with no losses even at the $5\%$ threshold. The margin grows sharply as the search tightens. At $\lambda=0.8$, Bellman solves $2.7\%$, $67.7\%$, $78.2\%$, and $65.3\%$ of instances at $B=1,100,1000,10000$, whereas MAME solves $41.8\%$, $100\%$, $100\%$, and $100\%$. The largest node reductions are $4.7\times$ for DoBell ($B{=}1000$, $\lambda{=}0.8$: $9.89$M against $46.44$M) and $13.9\times$ for MAME ($B{=}100$, $\lambda{=}0.6$: $489$k against $6.82$M). Solution lengths agree to within $0.3$ moves at every $\lambda\geq0.4$; at the degenerate greedy setting $B{=}1$, $\lambda{=}0$ all three operators return long solutions ($74.8$, $97.6$, $72.2$) and DoBell is the worst of the three.

\smallskip \noindent \textbf{15-Tile.} MAME generates strictly fewer nodes than Bellman in all $20$ configurations, with reductions up to $17.1\times$ ($B{=}1$, $\lambda{=}0.8$: $712$ against $12.2$k), and never loses. DoBell generates strictly fewer nodes in $15$ of $20$; the five exceptions are $B{=}1$ with $\lambda\in\{0,0.2,0.4\}$ and $\lambda{=}0.4$ with $B\in\{100,1000\}$. In the $B{=}1$ exceptions it returns shorter solutions in exchange ($61.3$, $59.4$, $57.5$ against Bellman's $73.3$, $67.7$, $62.6$); in the two $\lambda{=}0.4$ exceptions the extra work buys at most $1.4$ moves and is not a favorable trade, the worst case being $86.9$k nodes against Bellman's $22.3$k at $B{=}100$. Neither operator ever returns a longer solution than Bellman on this benchmark, and both are $10$--$20\%$ shorter at $B{=}1$.

\smallskip \noindent \textbf{35-Tile.} Once $B\geq100$ the batch rather than the heuristic determines the node count, and all three operators agree to within $1\%$ ($50.0$k at $B{=}100$, $484$--$486$k at $B{=}1000$, $9.36$M at $B{=}20000$). The only separation above the $5\%$ band appears at $B{=}1$, $\lambda{=}0.8$, where MAME generates $636$ nodes against Bellman's $697$. This benchmark is a tie, in either direction.

\smallskip \noindent \textbf{Lights Out.} The advantage is concentrated where heuristic quality matters. At $\lambda{=}0.8$, MAME generates $2.0$--$3.1\times$ fewer nodes than Bellman ($156$k against $491$k at $B{=}1$; $1.76$M against $4.33$M at $B{=}100$; $2.40$M against $4.78$M at $B{=}1000$), and at $\lambda{=}0.6$ it retains a $1.3$--$1.4\times$ advantage. At $\lambda\leq0.2$ the ordering reverses for the two smaller batches: with $B{=}1$, $\lambda{=}0$, Bellman generates $4.5$k nodes against DoBell's $18.8$k and MAME's $69.3$k. Solution lengths are within $0.1$ moves of each other in every cell, so these differences are pure search effort, and Bellman's advantage occurs in the regime where every method already solves every instance cheaply. DoBell tracks Bellman closely throughout, consistent with the near-continuous target copying discussed in Section~\ref{sec:Evaluation}.

\end{document}